\pdfoutput=1
\documentclass[]{kling/kling}

\usepackage{microtype}
\usepackage{graphicx}
\usepackage{subcaption}
\usepackage{csquotes}
\usepackage{afterpage}

\usepackage{amsmath}
\usepackage{amssymb}
\usepackage{mathtools}
\usepackage{amsthm}
\usepackage{xspace}
\usepackage{colortbl}
\usepackage{multirow}
\usepackage{longtable}
\usepackage{makecell}
\usepackage{threeparttable}
\usepackage{enumitem}
\usepackage{wrapfig}
\usepackage{nicefrac}
\usepackage{pifont}
\usepackage{tikz}
\usetikzlibrary{arrows.meta,positioning,fit,backgrounds,calc,decorations.pathreplacing}

\usepackage{keye-colors}
\definecolor{PPink}{HTML}{232326}
\definecolor{PPsoft}{HTML}{5B636E}
\definecolor{PPhair}{HTML}{CBCCD4}
\definecolor{PPaccent}{HTML}{3D49B8}
\definecolor{PPwash}{HTML}{EEF0FC}
\definecolor{PPsecond}{HTML}{D9621A}
\definecolor{PPok}{HTML}{1E9E73}
\definecolor{PPbad}{HTML}{D23A30}

\usepackage{pretty}
\newcommand{\critic}{\textsc{OneCritic}}

\definecolor{FigInk}{HTML}{333333}
\definecolor{FigMuted}{HTML}{6B7280}
\definecolor{FigHair}{HTML}{C9CFD8}

\definecolor{CaB}{HTML}{E9F0FA}  \definecolor{CaL}{HTML}{AFC6E4}  \definecolor{CaK}{HTML}{2F4B7C}
\definecolor{CbA}{HTML}{FCF1E6}  \definecolor{CbAL}{HTML}{E8C39E} \definecolor{CbK}{HTML}{8A5A1E}
\definecolor{CcG}{HTML}{E9F4EE}  \definecolor{CcGL}{HTML}{B0D6C1} \definecolor{CcK}{HTML}{2C6B45}
\definecolor{CdN}{HTML}{F4F5F7}  \definecolor{CdNL}{HTML}{D3D8DE} \definecolor{CdK}{HTML}{3A3F45}

\tikzset{
  cardB/.style={draw=none, fill=CaB, rounded corners=6pt, font=\sffamily\scriptsize, text=CaK, align=center, inner sep=4pt},
  cardA/.style={draw=none, fill=CbA, rounded corners=6pt, font=\sffamily\scriptsize, text=CbK, align=center, inner sep=4pt},
  cardG/.style={draw=none, fill=CcG, rounded corners=6pt, font=\sffamily\scriptsize, text=CcK, align=center, inner sep=4pt},
  cardN/.style={draw=none, fill=CdN, rounded corners=6pt, font=\sffamily\scriptsize, text=CdK, align=center, inner sep=4pt},
  chip/.style={draw=white, fill=white, line width=.8pt, rounded corners=3.5pt, font=\sffamily\scriptsize, text=FigInk, align=center, inner sep=3pt},
  ttl/.style={font=\sffamily\small\bfseries, text=FigInk},
  note/.style={font=\sffamily\scriptsize, text=FigMuted},
  body/.style={font=\sffamily\scriptsize, text=FigInk},
  arr/.style={-{Stealth[length=4.5pt,width=3.5pt]}, line width=.8pt, draw=FigHair},
  arrB/.style={-{Stealth[length=4pt,width=3pt]}, line width=.7pt, draw=CaK},
  dasharr/.style={-{Stealth[length=3.5pt,width=2.5pt]}, line width=.5pt, dashed, draw=FigHair!80!black},
  concl/.style={fill=CaB, draw=none, rounded corners=3pt, font=\sffamily\scriptsize, text=CaK, align=center, inner sep=5pt},
  conclA/.style={fill=CbA, draw=none, rounded corners=3pt, font=\sffamily\scriptsize, text=CbK, align=center, inner sep=5pt},
  conclG/.style={fill=CcG, draw=none, rounded corners=3pt, font=\sffamily\scriptsize, text=CcK, align=center, inner sep=5pt},
}

\tikzset{
  fbase/.style={chip}, fbox/.style={chip}, fgray/.style={cardN}, fblue/.style={cardB},
  forange/.style={cardA}, fgreen/.style={cardG}, fpurple/.style={cardB}, fred/.style={cardA},
  fgroup/.style={cardN}, ftitle/.style={ttl}, fcap/.style={note},
  farr/.style={arr}, farrb/.style={arrB}, fdash/.style={dasharr},
}

\definecolor{BgWarm}{HTML}{FAF1EA}
\definecolor{BgCool}{HTML}{F3F2FA}
\tikzset{
  band/.style={fill=BgWarm, rounded corners=3pt, draw=none},
  bandCool/.style={fill=BgCool, rounded corners=3pt, draw=none},
  wcard/.style={fill=white, rounded corners=4pt, draw=none, inner sep=5pt,
                font=\sffamily\footnotesize, text=FigInk, align=center},
  shadowcard/.style={fill=FigHair!45, rounded corners=4pt, draw=none, inner sep=5pt},
  dashbox/.style={draw=CbAL, dashed, line width=1pt, rounded corners=8pt, fill=none},
  dashboxG/.style={draw=CcGL, dashed, line width=1pt, rounded corners=8pt, fill=none},
  cnum/.style={circle, fill=CaK, text=white, font=\sffamily\footnotesize\bfseries,
               inner sep=0pt, minimum size=0.42cm},
  cnumA/.style={circle, fill=CbK, text=white, font=\sffamily\footnotesize\bfseries,
                inner sep=0pt, minimum size=0.42cm},
  cnumG/.style={circle, fill=CcK, text=white, font=\sffamily\footnotesize\bfseries,
                inner sep=0pt, minimum size=0.42cm},
  thick/.style={-{Stealth[length=6pt,width=5pt]}, line width=1.4pt, draw=FigMuted},
  head/.style={font=\sffamily\footnotesize\bfseries, text=CaK},
}

\titleformat*{\paragraph}{\normalsize\sffamily\bfseries}

\newcommand{\NeedspaceGuard}[1]{%
  \par\begingroup
  \dimen0=#1\relax
  \dimen2=\pagegoal\advance\dimen2 by -\pagetotal
  \ifdim\dimen2>0pt\ifdim\dimen0>\dimen2\endgroup\newpage\else\endgroup\fi\else\endgroup\fi
}
\newcommand{\cbullet}[1]{\noindent\hangindent=1.3em\hangafter=1 \textbullet\hspace{0.5em}#1\par}


\definecolor{rowhi}{HTML}{EFF9ED}
\definecolor{gainpos}{HTML}{2A7A1B}

\title{OneCritic: Unified Video Generation Evaluation via Self-Evolving Harnesses and Verifiable RL}
\headertext{OneCritic}

\author[]{KlingAI Research}

\abstract{\fontsize{8.9}{10.6}\selectfont\noindent\textbf{Abstract.} Building a unified critic for omni-modal video generation (synthesizing multi-shot clips from arbitrary combinations of text, reference images, reference videos, and audio) faces a dual non-stationarity: evolving diffusion generators continuously shift defect modes, while downstream applications require changing evaluation rules. Prompt-driven workflows stay bounded by frozen multimodal LLM (MLLM) perception and grow into bloated scaffolds. Per-criterion reward models incur steep labeling costs and turn obsolete as label systems change. We present \textbf{\critic{}}, a self-evolving evaluation system built around a bidirectional harness--RL flywheel. On the harness side, \critic{} replaces monolithic judging with agentic context extraction, dynamic partition routing, global temporal recall, selective tool-augmented verification, and policy-decoupled adjudication over one auditable evidence format. Separating runtime-enforced orchestration from editable knowledge enables dual-sandbox controlled recursive self-improvement (RSI) to evolve topology, tools, and boundaries from first-failing-step attribution, hardening stable \texttt{skill}s into runtime code while accumulating execution trajectories. On the RL side, we introduce unified verifiable RL via evidence-set matching to counter reward hacking and long-horizon gradient noise. Joint semantic and spatio-temporal verification blocks guessing right verdicts from drifted evidence, while group-relative optimization branching from frozen shared-anchor prefixes focuses gradients squarely on recall and verification. Co-evolution is asymmetric across cycles: Cycle~1 RSI adds defensive clauses, tools, and multimodal few-shot scaffolds under frozen backbones, whereas after RL internalizes defect perception and decision boundaries, Cycle~2 reverses RSI to streamline prompts, prune redundant calls, and cut average token usage. Across 21 production visual and audio criteria, \critic{} narrows cross-backbone gaps without training, lifts our foundation model past closed frontier backbones on the seven RL-trained visual criteria, and runs at scale across KlingAI's training-data curation and automated evaluation pipelines.
}

\metadata[Date]{\today}
\metadata[Keywords]{Video Generation Evaluation; Evaluation Harness; Recursive Self-Improvement; Verifiable RL}

\begin{document}

\maketitle

\vspace{-2pt}
\noindent\begin{minipage}{\textwidth}
  \centering
  \setlength{\abovecaptionskip}{4pt}
  \setlength{\belowcaptionskip}{0pt}
  \captionsetup{font=footnotesize}
  \includegraphics[width=0.92\textwidth]{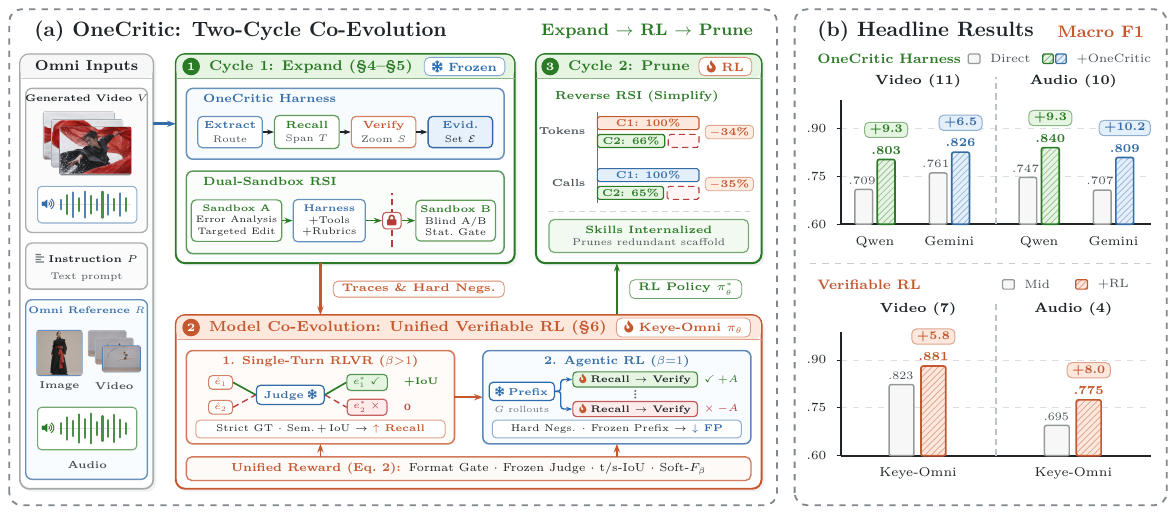}
  \captionof{figure}{\textbf{OneCritic: two-cycle Harness--RL co-evolution (Expand $\to$ RL $\to$ Prune).} \textbf{(a)} Omni inputs (generated audio-video $V$, instruction $P$, and omni reference $R$) run Cycle~1 frozen dual-sandbox RSI (\cref{sec:framework,sec:rsi}), feed traces into unified verifiable RL (\cref{sec:coevolution}; RLVR $\beta>1$, Agentic RL $\beta=1$, \cref{eq:rlvr}), and enter Cycle~2 reverse RSI cutting average token usage ($-$34\%) and model calls ($-$35\%). \textbf{(b)} Training-free Macro F1 gains across 11 video and 10 audio criteria (top), and verifiable RL gains on \texttt{Keye-Omni} across 7 video and 4 audio criteria (bottom).}
  \label{fig:teaser}
\end{minipage}

\clearpage
{\small\tableofcontents}
\clearpage

\NeedspaceGuard{6\baselineskip}\section{Introduction}
\label{sec:intro}

Video generation in production is now omni-modal. A single request combines multiple subjects, shot transitions, synchronized audio, and reference assets that must be preserved. Evaluation teams therefore check picture quality, motion quality, instruction adherence, cross-shot and reference consistency, and audio fidelity. Auditing such a clip means identifying, for every defect, which dimension failed, when and where it occurred, and on what evidence. Prior work follows two main routes. The first probes general multimodal LLMs (MLLMs) as zero-shot inspectors, with mostly negative results: frontier models trail human experts widely on artifact detection and video critique~\citep{tang2026artifactbench,liu2025uve,song2025vfeval}, miss half the localized errors~\citep{chinchure2025spotlight}, and overlook physical glitches~\citep{zhang2026physioneval,fu2025learning}. Generative artifacts are scarce in pretraining data, and semantic vision encoders discard the low-level irregularities that characterize them~\citep{tong2024eyes,lin2025seeing}.

The second route builds specialists. Benchmark suites assign a separate operator to each dimension~\citep{huang2023vbench,liu2023evalcrafter}, and learned critics post-train smaller models on dedicated human-annotated corpora per label family~\citep{he2025videoscore2,liu2025improving,lian2025solireward,wu2025qsave,li2025worldmodelbench,bansal2025videophy2,zhang2025qeval100k,wang2026thinking,wang2026cac}. Specialists are strong inside their narrow training domain, yet they do not scale with a growing taxonomy. Each new criterion demands a new annotation campaign, performance drops sharply on unseen generators or domains~\citep{chandra2025deepfakeeval2024,chen2024gaia}, and industrial evaluation now spans hundreds of visual and audio criteria whose definitions evolve faster than classifiers can be retrained.

Three shifts motivate re-examining general MLLMs at the scale of a full evaluation system. First, many criteria depend on world knowledge rather than low-level pixels (such as text semantics, instruction satisfaction, or reference identity), and large models steadily gain that knowledge~\citep{comanici2025gemini,liu2025videoreasonbench}. Second, one backbone emitting one evidence format can weigh dimensions jointly when needed~\citep{liu2025uve}, matching how human reviewers judge a clip. Unified output does not require one context: inspecting every dimension together hurts accuracy (\cref{sec:rsi:casestudy}), so \critic{} splits the inspection while unifying the format. Third, a strong MLLM can onboard new criteria immediately through an editable rubric before any per-label training, amortizing downstream annotation across the full taxonomy. The central question is whether one general, self-evolving architecture can anchor an entire evaluation system that grows with the label taxonomy instead of the model count.

This paper investigates the capability boundary of general MLLMs across a production omni-modal evaluation system, what factors govern that boundary, and how MLLMs divide labor with specialists. We present \critic{}, a unified evaluation harness that covers visual and audio dimensions and adapts to new criteria and deployment rules by editing assets (\cref{fig:teaser}). \critic{} decomposes evaluation into four core orthogonal stages plus an optional video-level scoring stage (\cref{fig:framework}). Agentic context extraction and routing parse an observable checklist from the prompt and unprimed audio/video captions from the clip, forwarding only pertinent context to each partition. Each partition runs global spatio-temporal recall under a concise rubric to localize suspect intervals, coarse boxes, and objective observations, followed by tool-augmented verification using crops, instruments, and deployment-specific rubrics. Cross-partition collection then merges confirmed records into per-criterion verdicts and optional clip ratings, keeping every conclusion traceable to spans, boxes, and reasons.

Our study yields four findings. (i)~Structural decomposition narrows cross-backbone performance gaps without weight updates, lifting both mid-tier (\texttt{Qwen-3.8-Flash} for video, \texttt{Qwen-3.8-Omni-Flash} for audio) and frontier (\texttt{Gemini-4-Argon}) models across all 21 criteria (\cref{tab:training-free}). (ii)~Combining unrelated criteria in one context causes \textbf{attention dilution}, as irrelevant rubric clauses expand the decision space. Treating partition granularity as an editable RSI asset lets \critic{} merge anchor-aligned criteria cheaply and split unanchored high-complexity criteria into entity-anchored sub-partitions (\cref{sec:rsi:casestudy}). (iii)~Separating objective recall from policy adjudication allows one harness to serve automatic evaluation, PT/CT filtering, and strict QT curation via rubric swaps alone. Decoupling every asset also enables dual-sandbox controlled recursive self-improvement (RSI) gated by measured variance. (iv)~Harness trajectories enable model--harness co-evolution via verifiable RL: mid-training priors and single-turn spatio-temporal RLVR sharpen localized perception in \texttt{Keye-Omni}, Agentic RL aligns deployment tolerances on production feedback, and post-RL RSI compresses the harness without sacrificing F1 (\cref{sec:coevolution}). These results point to a unified critic that integrates specialists as verification tools instead of competing with them.

\begin{table}[t]
\centering\small
\caption{\textbf{Deployment scenarios of \critic{}.} Offline scenarios require generative, auditable outputs; outcome reward modeling requires only a discriminative scalar signal. Status is as of writing.}
\label{tab:scenarios}
\setlength{\tabcolsep}{5.5pt}
\renewcommand{\arraystretch}{1.16}
\begingroup\setbox0=\hbox{%
\begin{tabular}{l p{5.9cm} c c l}
\toprule
Role & Core Objective & Regime & Output & Status \\
\midrule
\rowcolor{rowhi}\textbf{Automated Evaluation} & Scales automated evaluation; reduces manual auditing & Offline & Generative & \textcolor{gainpos}{\textbf{Deployed}} \\
\rowcolor{rowhi}\textbf{Data Quality Critic} & Scores, tags, and filters training data across PT/CT/QT & Offline & Generative & \textcolor{gainpos}{\textbf{Deployed}} \\
Outcome Reward Model & Provides scalar rewards over on-policy generations in RL & Online & Discriminative & Planned \\
Process Reward Model & Supervises multi-turn video-agent trajectories step-by-step & Online & Discriminative & Planned \\
\bottomrule
\end{tabular}%
}
\ifdim\wd0>\linewidth\resizebox{\linewidth}{!}{\usebox0}\else\usebox0\fi\endgroup
\end{table}

\critic{} is deployed in KlingAI's automatic evaluation and training-data quality pipelines (\cref{tab:scenarios}), and is planned as an outcome reward for post-training and a process reward for video agents. In production, the harness onboards new standards on frontier models immediately while collecting execution trajectories. Co-evolving our own \texttt{Keye-Omni} inside the same harness further raises recall and alignment, surpassing closed frontier backbones on the seven RL-trained visual criteria while narrowing the gap on audio (\cref{sec:coevolution}).

\textbf{Contributions}\par\vspace{4pt}

\cbullet{\textbf{Orthogonally Factorized Evaluation Harness (\cref{sec:framework}):} We present \critic{}, decoupling objective perception from policy adjudication, global temporal screening from tool-grounded spatial verification, and context extraction by partition. Without training, \critic{} lifts all 21 criteria, cutting the 11-criterion visual F1 gap between \texttt{Gemini-4-Argon} and \texttt{Qwen-3.8-Flash} from 5.2 to 2.3 points (while lifting \texttt{Qwen-3.8-Omni-Flash} by +9.3 and \texttt{Gemini-4-Argon} by +10.2 points across 10 audio criteria) and supporting automated evaluation alongside PT/CT/QT filtering via rubric swaps.}

\cbullet{\textbf{Dual-Sandbox Controlled RSI and Adaptive Granularity Routing (\cref{sec:rsi}):} We introduce four-layer asset decoupling, adaptive partition merging and splitting, first-failing-step trajectory attribution, and Student-Rollout / Teacher-Verifier sandbox isolation under variance gating. With backbone weights frozen, controlled RSI lifts Action Adherence F1 from .789 to .935 on the 200-clip Action Adherence development split while rejecting noisy edits below statistical thresholds.}

\cbullet{\textbf{Model--Harness Co-Evolution via Verifiable RL (\cref{sec:coevolution}):} We combine 150K mid-training harness trajectories, judge-matched spatio-temporal RLVR ($\beta > 1$), and frozen-anchor Agentic RL ($\beta = 1$) under one unified evidence-set reward. At the RLVR stage, \texttt{Keye-Omni} improves over its mid-training baseline by +5.8 points on seven visual criteria (.823 $\to$ .881) and +8.0 points on four audio criteria (.695 $\to$ .775; overall .777 $\to$ .842, +6.6 points), enabling post-RL RSI to streamline pipelines and cut average token usage by 34\% without sacrificing F1.}

\NeedspaceGuard{6\baselineskip}\section{Related Work}
\label{sec:related}

A usable evaluation system for omni-modal video generation must cover audio-visual dimensions with grounded diagnostics (pinpointing when, where, why, and how severely a clip fails) while adapting cleanly as deployment standards change. Prior work spans zero-shot MLLM inspectors, per-label specialist detectors, scoring reward models, evaluation agents, and defect-localization rewards. None of these routes combines grounded audio-visual diagnostics with zero-retrain policy swaps and model--harness co-evolution (\cref{tab:related}).

\textbf{Specialist metrics and detectors} represent the earliest paradigm in video generation evaluation. Benchmark suites score each dimension with its own operator~\citep{huang2023vbench,liu2023evalcrafter}; quality regressors are fitted to ten thousand or more rated clips~\citep{kou2024subjectivealigned,wu2022exploring}; artifact localizers need region-level labels~\citep{liang2023rich}. Inside their domain they remain hard to beat, as fine-tuned specialists do in text classification~\citep{bucher2024finetuned,pecher2024comparing}, and outside it they degrade sharply: detectors lose close to half of their AUC on in-the-wild data~\citep{chandra2025deepfakeeval2024}, and metrics transplanted to a new kind of content correlate weakly with human ratings~\citep{chen2024gaia}. Learned critics carry the same pattern into the MLLM era: a 2B--9B model post-trained with supervised fine-tuning and then reinforcement learning on $10^4$ to $10^5$ human labels of one family~\citep{wu2025qsave,lian2025solireward,li2025worldmodelbench,bansal2025videophy2}, up to nearly a million ratings for a unified quality scorer~\citep{zhang2025qeval100k}. REACT trains one 7B model on 15K expert-annotated frame pairs for structural distortion alone~\citep{wang2026thinking}, and DeeptraceReward needs 4.3K box-and-timestamp annotations for one notion of fakeness~\citep{fu2025learning}. Each family is a separate annotation campaign.

\textbf{General MLLMs as zero-shot inspectors} are the other route, and the benchmarks that probe it are mostly negative. On artifact detection the strongest model trails human experts by about 40 points~\citep{tang2026artifactbench}; on judging and critiquing generated video the gap exceeds 30 points~\citep{liu2025uve,song2025vfeval}; models localize about half as many errors as people~\citep{chinchure2025spotlight} and miss most physical glitches that untrained viewers catch~\citep{zhang2026physioneval}. These studies probe one call on one benchmark. We ask the same question of a decomposed evaluation harness over a full label system, where the answer turns out to depend less on the backbone than on how the work is divided.

\textbf{Scoring reward models} predict scalar human preferences accurately but provide no localized diagnostic evidence. VideoScore regresses five perceptual axes from 37.6K rated clips~\citep{he2024videoscore}; VideoScore2 adds a reasoning pass before the score~\citep{he2025videoscore2}; VideoReward separates visual quality, motion quality, and text alignment and learns comparisons directly~\citep{liu2025improving}; VisionReward decomposes judgment into sixty-four binary questions aggregated linearly~\citep{xu2024visionreward}; UnifiedReward trains one model across image and video generation and understanding~\citep{wang2025unified}. In image generation, recent work also probes pretrained MLLMs directly as zero-shot reward models, as in SpectraReward~\citep{huang2026readitback}. Their benchmarks, down to VideoRewardBench, evaluate preference ordering instead of defect records~\citep{zhang2025videorewardbench}. VisionReward is closest to our structure because its checklist spans a dimension tree, yet its questions are fixed at design time, answered at the video level, and return neither timestamps nor boxes. Its own results confirm that a single judge transfers weakly across new axes without retraining.

\textbf{Evaluation agents} reason with tools and explain themselves. VideoGen-Eval routes timing-sensitive dimensions to dedicated operators and keeps the MLLM for semantic ones~\citep{yang2025videogeneval}; VISTA runs visual, audio, and context critiques in parallel with an adversarial judge, and uses a tournament to rank candidates~\citep{long2025vista}; VQQA turns scoring into question generation, answering, and prompt revision~\citep{song2026vqqa}; VideoArgus generates a per-sample rubric from the input and grounds every criterion with an evidence plan~\citep{zeng2026videoargus}; Verus-Insight trains one 8B model to plan an inspection, verify evidence, and aggregate it for artifact detection~\citep{zhang2026verusinsight}. A recent survey of thirteen such systems~\citep{you2026agentasajudge} finds that agent structure is mature while the tool layer is thin: only six of thirteen call any computer-vision tool, and only two return structured frame-level evidence rather than a supplementary score. Skyra, a forgery detector, annotates artifact type, explanation, timestamp, and box, and controls false positives by requiring each fake evidence to be paired with a real counterpart in a genuine clip~\citep{li2025skyra}; VideoScience-Judge emits a uniform JSON record per tool reading for scientific reasoning~\citep{hu2025benchmarking}. Both lie outside video-generation evaluation and address a single task.

\textbf{Defect-localization rewards} return locations, one label family at a time. CaC scans globally, localizes spatially, and writes a structured chain of thought, trained with two rounds of GRPO~\citep{shao2024deepseekmath} and a spatio-temporal IoU reward~\citep{wang2026cac}. FIRM-Video splits the prompt into weighted atomic requirements and verifies each against temporal evidence before aggregating~\citep{zhang2026firmvideo}. Tool-augmented iterative RL further shows that an 8B judge can rival much larger models when its verdicts are tool-checked~\citep{xu2025incentivizing}.

Delegating perception to separate calls is established practice in long-video agents~\citep{long2026videonexus,zheng2026vibevideoagent}; what we study is the interface that determines what a delegated call returns. Anomaly-localization work opens the same question for vision-language models at large~\citep{zou2025unlocking}. Artifact-Bench shows why this matters: across nineteen mainstream MLLMs, artifact recognition is close to random in the hard setting~\citep{tang2026artifactbench}.

\textbf{Self-evolving harnesses.} Prompt and workflow optimizers search the text a model reads~\citep{khattab2023dspy,agrawal2025gepa,zhang2024aflow}, and recent work on video-understanding harnesses reports how easily such a search overfits its validation set~\citep{lin2026videoharnesssrsi}. Our protocol is closer in spirit to the reliable-leaderboard literature, which releases a new score only when it beats the previous best by more than the noise~\citep{blum2015ladder}; we apply that rule to an agent editing the harness assets: the split of dimensions, the tools and skill documents, and the rubrics. Work on many-instruction prompts explains why the search must also keep rubrics short: accuracy falls as instructions accumulate in one context~\citep{jaroslawicz2025how,martin2026classifier}, and competition between similar statements, more than length itself, is what degrades it~\citep{liu2026length}.

\textbf{Positioning against closest neighbors.} CaC and FIRM-Video are our closest neighbors: CaC scans in time before localizing in space, and FIRM-Video verifies atomic requirements one by one. We claim neither mechanism in isolation. Our contribution integrates both mechanisms into one audio-visual harness covering 21 core production criteria, paired with dual-sandbox RSI and verifiable RL co-evolution.

\begin{table*}[t]
\centering\small
\caption{\textbf{Comparison of \critic{} with prior video-generation evaluation paradigms.} Each row characterizes a model family reviewed in \cref{sec:related} along modality, grounded diagnostic outputs, tool use, and adaptation mechanisms (\yes~all representatives, \partialmark~some, \no~none; V:~visual, A+V:~audio-visual). ``Policy Swap'' denotes switching deployment severity thresholds without retraining weights or rerunning global perception; ``Harness RSI'' denotes held-out gated evolution of routing, tools, and rubrics; ``Verifiable RL'' denotes post-training backbone weights with verifiable grounding or trajectory rewards.}
\label{tab:related}
\setlength{\tabcolsep}{4.0pt}
\begingroup\setbox0=\hbox{%
\begin{tabular}{l l c cccc c ccc}
\toprule
\multirow{2}{*}{Family} & \multirow{2}{*}{Representatives} & \multirow{2}{*}{Mod.} & \multicolumn{4}{c}{Output Granularity} & \multirow{2}{*}{Tools} & \multicolumn{3}{c}{Adaptation \& Learning} \\
\cmidrule(lr){4-7}\cmidrule(lr){9-11}
 & & & \makecell[b]{Temp.\\Loc.} & \makecell[b]{Spat.\\Loc.} & Reason & Severity & & \makecell[b]{Policy\\Swap} & \makecell[b]{Harness\\RSI} & \makecell[b]{Verifiable\\RL} \\
\midrule
Specialist detectors & VBench, DeeptraceReward, REACT & V & \partialmark & \partialmark & \partialmark & \no & \no & \no & \no & \partialmark \\
Scoring reward models & VideoScore2, VisionReward & V & \no & \no & \partialmark & \partialmark & \no & \no & \no & \partialmark \\
Evaluation agents & VISTA, VQQA, VideoArgus & V / A+V & \partialmark & \partialmark & \yes & \partialmark & \partialmark & \partialmark & \no & \no \\
Defect-loc.\ rewards & Skyra, CaC, FIRM-Video & V & \yes & \partialmark & \yes & \no & \partialmark & \no & \no & \yes \\
\midrule
\rowcolor{rowhi}\textbf{\critic{}} & \textbf{Ours} & \textbf{A+V} & \yes & \yes & \yes & \yes & \yes & \yes & \yes & \yes \\
\bottomrule
\end{tabular}%
}
\ifdim\wd0>\linewidth\resizebox{\linewidth}{!}{\usebox0}\else\usebox0\fi\endgroup
\end{table*}

\NeedspaceGuard{6\baselineskip}\section{Problem Formulation and Evaluation Protocol}
\label{sec:benchmark}
\label{sec:benchmark:formulation}
\label{sec:framework:formulation}

\paragraph{Evaluation scope and 21-point benchmark.}
Production video-generation evaluation spans hundreds of fine-grained criteria. In this paper, we focus our algorithms and experiments on 21 core criteria across six categories: visual quality, motion quality, instruction adherence, and consistency for video (11 criteria), together with audio instruction adherence and audio-visual synchronization for audio (10 criteria; \cref{tab:training-free,tab:main}). Each criterion is evaluated on a frozen benchmark of 200 curated evaluation clips (18.5\%--40\% positives). Every per-criterion F1 reported in this paper reflects relative performance on curated evaluation distributions instead of an absolute difficulty order. Complexity shifts substantially with script rarity (such as minority-language text), clip duration and motion density (60\,s+ multi-move camera trajectories), multi-asset reference conditioning (where three-view image packs make Reference-Image Consistency harder than Reference-Video Consistency), and whether a criterion carries explicit prompt or reference anchors (\cref{app:complexity}).

\paragraph{Contamination-controlled curation and double-blind evidence labeling.}
Each benchmark is constructed in two batches: a first batch sampled uniformly from diverse synthetic generation prompts and reviewed once, and a second batch sampled after automated coarse screening to deliberately over-represent hard negatives (clips flagged as suspicious by screening yet judged clean by humans). Disputed clips are removed prior to sampling, and sampling runs strictly without viewing any model output. Reviewers annotate independently in two blind passes; disagreements route to a second independent review rather than senior adjudication, with the reviewed resolution serving as the evaluation ground truth while both raw pass labels are preserved. Alongside video-level labels, visual criteria record temporal spans and key-frame bounding boxes for localization evaluation. Reviewer corrections to evidence items (corrected verdicts, spans, or rejection reasons) are retained as high-value hard negatives for trajectory diagnosis (\cref{sec:rsi}) and Agentic RL (\cref{sec:coevolution:agentic}).

\paragraph{Task formulation and grounded evidence representation.}
An evaluation request is formalized as a triple $x = (V, P, R)$: a generated video clip $V$ with its soundtrack, the generation instruction $P$, and optional reference assets $R$ (images, videos, or audio). Across all dimensions, \critic{} emits one unified output format, a set of structured evidence records
\begin{equation}
  \label{eq:evidence}
  e = \big(\ell,\;[t_s, t_e],\; \{b_f\}_{f \in K},\; o,\; r,\; s\big),
\end{equation}
where $\ell$ is a leaf label, $[t_s, t_e]$ is a temporal interval ($\varnothing$ for clip-global defects), $\{b_f\}_{f \in K}$ are bounding boxes over sampled key frames $K$ ($\varnothing$ for audio-only or global defects), $o$ is a policy-neutral objective observation, $r$ is a rubric-grounded reason, and $s \in \{0, 1, 2, 3, 4\}$ is severity. Only $r$ and $s$ depend on the deployment standard; $o$ remains policy-independent. Criterion-level verdicts follow directly from the confirmed evidence records: a clip violates a criterion iff at least one confirmed record has $s \ge 1$, with severity taken as the maximum over confirmed items, ensuring frame-level traceability.

\paragraph{Metrics and $(\theta, H)$ single-variable protocol.}
Each criterion is evaluated by three-run mean video-level precision, recall, and F1 (run-to-run spread within $\pm.02$), complemented by evidence-level temporal IoU (t-IoU) and spatial IoU (s-IoU). Because \critic{} co-evolves backbone weights $\theta$ and harness assets $H$, our experiments separate per-backbone convergence comparisons from strict single-variable controls. First, \cref{sec:framework:validation} compares training-free backbones under a shared rubric-tuned few-shot \texttt{direct} baseline against per-backbone RSI-converged \critic{} configurations (\cref{tab:training-free}), and toggles individual modules inside the fixed Instruction Adherence partition $(\theta_{\mathrm{Qwen}}, H_{\mathrm{IF}})$ (\cref{tab:harness-ablation}). Next, \cref{sec:rsi:casestudy} freezes $\theta_{\mathrm{frozen}}$ while evolving $H_0 \to H_{\mathrm{RSI}}$. Finally, \cref{sec:coevolution} measures RL weight gains under locked deployed harness $H^* \equiv H_{\mathrm{RSI}}^{\mathrm{mid}}$ (\cref{sec:coevolution:rlvr}) before running a controlled post-RL simplification study (\cref{sec:coevolution:loop}).

\NeedspaceGuard{6\baselineskip}\section{The OneCritic Evaluation Harness}
\label{sec:framework}

\begin{figure*}[t]
\centering
\includegraphics[width=\linewidth]{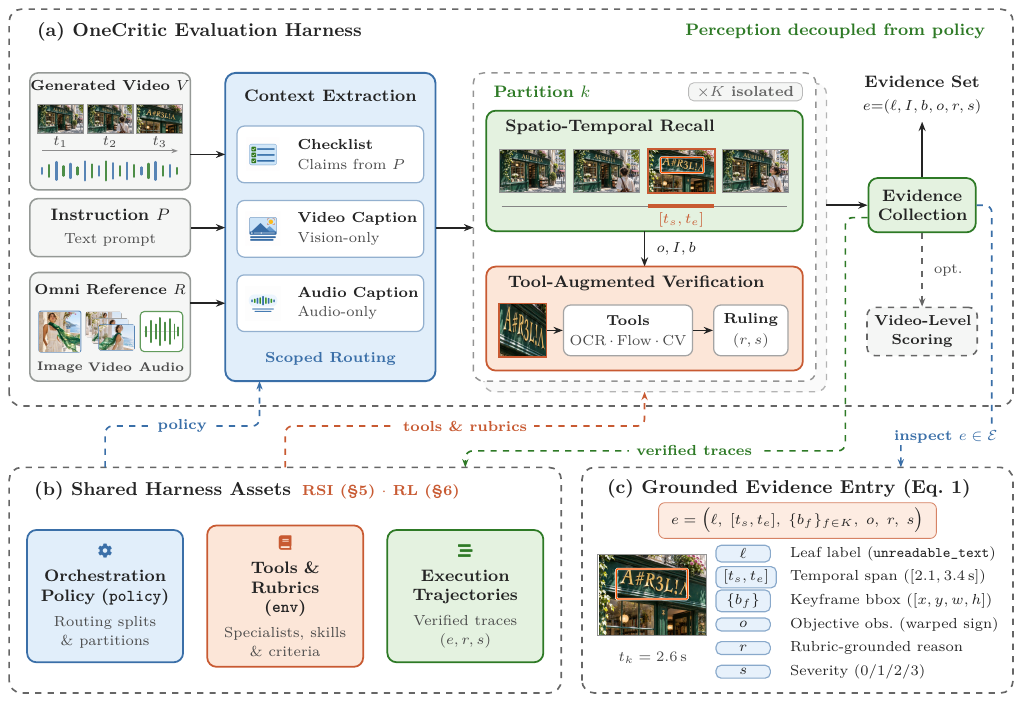}
\caption{\textbf{The \critic{} evaluation harness.} (a)~Four-stage pipeline from agentic context extraction and routing through spatio-temporal recall, tool-augmented verification, and evidence collection/scoring. (b)~Shared editable assets (\texttt{policy}, \texttt{env}) evolved via RSI and trajectories for RL. (c)~Grounded evidence entry (\cref{eq:evidence}) anchored to keyframe $t_k$.}
\label{fig:framework}
\end{figure*}

\paragraph{Execution architecture.}
\critic{} organizes omni-modal video evaluation into four core orthogonal stages plus an optional video-level scoring stage (\cref{fig:framework}a). First, agentic context extraction and routing preprocesses the media and instruction for the active dimensions and dispatches pertinent context to each dimension partition. Inside each partition, spatio-temporal recall scans the clip to localize candidate intervals, coarse boxes, and objective observations $o$. Tool-augmented verification then enhances local evidence via cropping, CV instruments, and acoustic specialists before assigning a reason $r$ and severity $s$ under the target rubric. Finally, evidence collection gathers verified outputs from all partitions into a unified evidence set $\mathcal{E}$, feeding an optional video-level scoring stage for clip ratings or pairwise GSB comparisons. All stages communicate strictly through the grounded evidence representation in \cref{eq:evidence} (\cref{fig:framework}c).

\paragraph{Shared harness assets.}
Supporting this execution flow are three shared assets decoupled from the inference runtime (\cref{fig:framework}b): the orchestration policy (\texttt{policy}), which governs partition splits, merges, and routing; the tool and rubric environment (\texttt{env}), which houses external specialists, skill documents, and rubrics with adjudicated case memory; and execution trajectories, which log every confirmed or rejected candidate alongside tool readings and rulings. Together, \texttt{policy} and \texttt{env} form the editable harness assets that can be iteratively refined via controlled RSI (\cref{sec:rsi}) without modifying model weights, while accumulated trajectories drive model--harness co-evolution via verifiable RL (\cref{sec:coevolution}).

\paragraph{Architectural advantages.}
This structure provides three practical advantages. (1)~\textbf{Focused perception and high-recall grounding:} selective routing and sequential temporal-then-spatial search isolate relevant cues and sharpen detection on small, low-level, and transient artifacts (\cref{sec:framework:master,sec:framework:recall,sec:framework:verifier}). (2)~\textbf{Policy-decoupled adaptability:} separating objective observations $o$ from rubric rulings $(r,s)$ lets teams switch between automatic evaluation and strict data filtering without rerunning upstream recall (\cref{sec:framework:verifier}). (3)~\textbf{Modularity and evolvability:} the unified evidence interface allows any specialist tool, partition, or MLLM backbone to be swapped independently, supporting both weight-free RSI over shared assets (\cref{sec:rsi}) and trajectory-driven RL alignment (\cref{sec:coevolution}).

\subsection{Agentic Context Extraction and Routing}
\label{sec:framework:master}

\paragraph{Agentic media preprocessing and context parsing.}
Instead of running a fixed preprocessing script, an orchestrating agent inspects the evaluation request $x = (V, P, R)$ and active criteria to choose the needed preprocessing steps. On demand, it invokes lightweight media tools such as 24\,fps \texttt{TransNetV2}~\citep{soucek2024transnetv2} for shot-cut boundaries or \texttt{HTDemucs}~\citep{rouard2023htdemucs}/\texttt{CDX23}~\citep{uhlich2023cdx23} to separate accompaniment and clean dialogue stems. It also dispatches modality-isolated sub-calls that watch the video without seeing $P$ (vision-only structured caption), listen to the soundtrack or separated stems without seeing $P$ (audio-only structured caption), or parse $P$ alone into an observable checklist. Isolating these extractors prevents intended-content priming while avoiding unnecessary computation.

\paragraph{Selective context routing.}
Once extraction completes, the orchestrating agent selects and forwards only the pertinent preprocessed signals, checklist items, caption fields, and reference assets $R$ to each downstream dimension partition. As detailed in \cref{sec:rsi:casestudy}, this extract-once, route-selectively design governs partition granularity in controlled RSI: criteria sharing the same preprocessed signals and prompt/reference anchors merge cheaply, while unanchored high-complexity criteria route to dedicated sub-partitions.

\subsection{Global Screening and Spatio-Temporal Recall}
\label{sec:framework:recall}

\paragraph{Global sweep with objective observations.}
Each dimension partition covers a group of related criteria (such as instruction adherence, motion quality, visual quality, or an audio group) and runs recall and verification in sequence. Recall sweeps the entire clip under a short, general rubric to localize suspect temporal intervals, coarse spatial bounding boxes, and an objective observation $o$ (e.g., ``2.1--3.4\,s, distorted or illegible text on the sign''). It describes what occurs without rendering a policy verdict, isolating basic perception and narrowing downstream attention to a few candidate segments. Most recall errors are cheap false positives that verification later rejects, avoiding expensive missed defects.

\begin{figure*}[t]
\centering
\includegraphics[width=\linewidth]{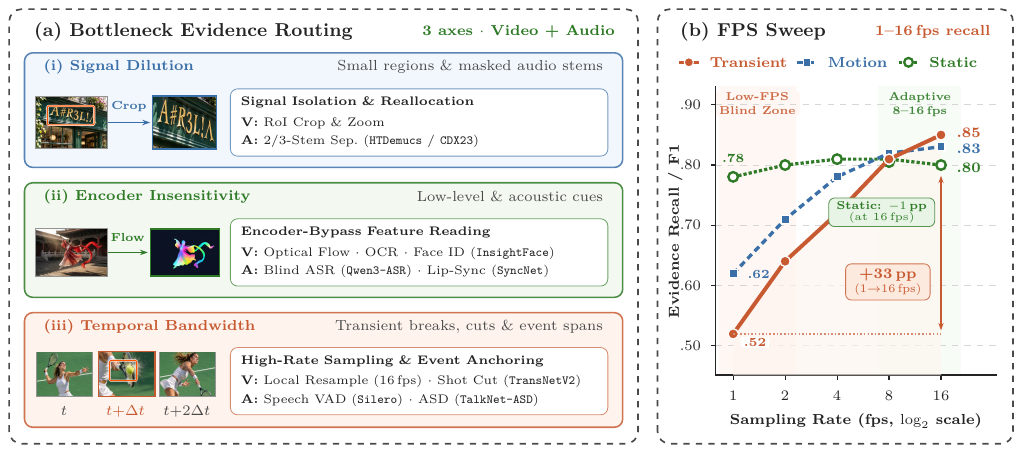}
\caption{\textbf{Bottleneck evidence routing and recall frame-rate bandwidth.} (a)~Three physical bottlenecks (signal dilution, encoder insensitivity, and temporal bandwidth) mapped to video and audio specialists. (b)~Recall FPS sweep on expert-annotated evidence: transient and motion defects benefit up to 16\,fps, while static defects peak at 4--8\,fps.}
\label{fig:insight1}
\end{figure*}

\paragraph{Per-criterion perceptual bandwidth.}
Recall frame rate is a structural design parameter, not a uniform compute knob. As shown in \cref{fig:insight1}b, raising sampling from 1 to 16\,fps lifts expert-annotated evidence recall on transient defects from .52 to .85 (+33\,pp) and on motion defects from .62 to .83; in contrast, static defects peak at .81 at 4--8\,fps and slip to .80 at 16\,fps because the shared vision-token budget leaves lower spatial resolution per frame. \critic{} therefore configures recall frame rates per criterion and reserves on-demand temporal resampling for local verification.

\begin{figure*}[t]
\centering
\includegraphics[width=\linewidth]{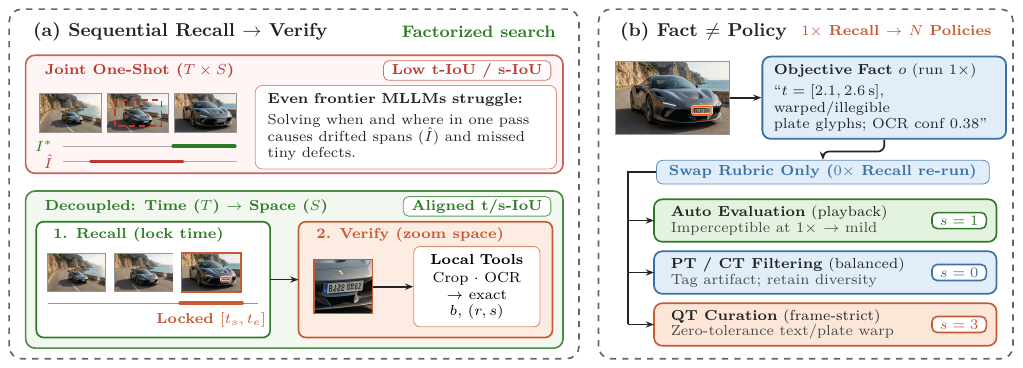}
\caption{\textbf{Two core structural decouplings in \critic{}.} (a)~Sequential Recall $\to$ Verify: locking 1D time $T$ before zooming into local space $S$ avoids joint spatio-temporal drift. (b)~Fact $\neq$ Policy: caching objective observations $o$ once enables $0\times$-recall re-adjudication across deployment rubrics.}
\label{fig:designs}
\end{figure*}

\paragraph{Sequential temporal recall and spatial verification.}
Asking a single model call to predict both a temporal interval $[t_s, t_e]$ and a spatial bounding box $b$ forces a joint search over $T \times S$. Even frontier models such as \texttt{Gemini-4-Argon} achieve low temporal IoU (t-IoU) and spatial IoU (s-IoU) under one-shot joint prediction, because simultaneously pinpointing when and where a subtle artifact occurs across a whole clip causes drifted intervals and missed small regions (\cref{fig:designs}a). Because defect search is separable across time and space, splitting global temporal screening (locking 1D span $[t_s, t_e]$) from local spatial inspection (zooming crops and tools inside that window) converts a hard joint localization problem into sequential local inspection, yielding sharp accuracy and localization gains (\cref{tab:harness-ablation}b in \cref{sec:framework:validation}).

\subsection{Tool-Augmented Verification and Adjudication}
\label{sec:framework:verifier}

\paragraph{Evidence enhancement via crops, specialists, and resampling.}
Verification examines one suspect segment at a time and routes candidate evidence to lightweight specialists according to three physical perceptual bottlenecks (\cref{fig:insight1}a):
(i)~Signal dilution: small text or distant objects lose pixels under whole-frame downsampling, while quiet background music or speech is masked in mixed audio; RoI cropping and zoom restore spatial resolution, and \texttt{HTDemucs} (2-stem) / \texttt{CDX23} (3-stem) separation isolates dialogue, music, and SFX.
(ii)~Encoder insensitivity: semantic vision and audio encoders discard low-level irregularity~\citep{tong2024eyes,lin2025seeing}, identity consistency, and fine synchronization cues, while burned-in text induces cross-modal subtitle-copying; external readers (optical flow, OCR, and \texttt{InsightFace}~\citep{deng2019arcface} on video, alongside blind \texttt{Qwen3-ASR} and \texttt{SyncNet}~\citep{chung2016syncnet} on audio) bypass these blind spots.
(iii)~Temporal bandwidth: transient morphing, exact shot cuts, and speech spans require temporal precision missed by uniform low-fps decoding, whereas feeding native 24\,fps frames burns prohibitive vision tokens; \critic{} combines on-demand 16\,fps local resampling with cheap 24\,fps \texttt{TransNetV2} pre-cuts and frame-accurate acoustic anchors (\texttt{Silero VAD}~\citep{silero2021vad} and \texttt{TalkNet-ASD}~\citep{tao2021talknet}).
We retain an instrument only when it addresses a physical granularity gap, offloads prohibitive frame tokens, or enforces modality isolation against cross-modal shortcuts, while actively pruning legacy semantic classifiers already surpassed by modern Omni MLLMs (\cref{tab:tools}).

\paragraph{Policy-decoupled adjudication.}
With the enhanced segment, tool readings, leaf-label rubric, and (when needed) multimodal demonstrations in hand, verification confirms or rejects each candidate and assigns a reason $r$ and severity $s$. A single unified rubric cannot serve all deployment stages because data and product regimes enforce distinct tolerances: pre-training and continued-training (PT/CT) filters relax fine-grained checks so simpler rubrics keep the MLLM focused on major defects, quality-tuning (QT) curation enforces frame-strict thresholds, and user-facing auto-evaluation follows playback-level rules. Consequently, the same objective observation $o$ (such as a localized signage or license-plate smear) receives $s=3$ under strict QT curation yet $s=0$ (retained) under PT/CT filtering. Systems that cache only final verdicts become stale whenever policy shifts; separating objective observations $o$ from rubric-dependent rulings $(r,s)$ keeps perception $O(1)$ across policy edits with $0\times$ recall re-run (\cref{fig:designs}b).

\subsection{Evidence Collection and Video Scoring}
\label{sec:framework:aggregation}

\paragraph{Cross-partition evidence collection.}
Each dimension partition independently inspects its assigned criteria and emits verified evidence records (\cref{eq:evidence}). The collection stage gathers all per-partition outputs into a single unified evidence set $\mathcal{E} = \bigcup_k \mathcal{E}_k$, preserving every confirmed defect's leaf label, temporal interval, key-frame bounding boxes, objective observation, reason, and severity within one auditable trace.

\paragraph{Video-level scoring and optional GSB.}
From the collected cross-partition evidence $\mathcal{E}$, downstream applications obtain criterion-level verdicts and, when required, a clip-level \textbf{video score} or \textbf{pairwise Good--Same--Bad (GSB) comparison}. An optional scoring MLLM (or lightweight readout) composes the verified evidence across partitions into a calibrated rating or GSB preference, weighing defect severities and cross-dimension interactions without altering any underlying criterion-level evidence.

\subsection{Empirical Validation of Harness Design}
\label{sec:framework:validation}

\paragraph{Training-free cross-backbone lift and gap compression across 21 criteria.}
Before any model-weight training, \cref{tab:training-free} reports training-free evaluation across all 21 criteria (11 visual and 10 audio), comparing single-call direct prompting against \critic{} on two backbone tiers: the mid-tier Qwen family (\texttt{Qwen-3.8-Flash} for visual criteria and \texttt{Qwen-3.8-Omni-Flash} for audio criteria) and frontier \texttt{Gemini-4-Argon} (uniform 24\,fps video mode). Under \texttt{direct}, both backbones share the exact same single-call prompt, refined against the official rubrics and augmented with multimodal few-shot demonstrations; under +\critic{}, each backbone evolves via controlled RSI (\cref{sec:rsi}) to convergence. Even against this tuned baseline, \critic{} lifts every single criterion. Across all 11 visual criteria, it raises \texttt{Qwen-3.8-Flash} by +9.3 points (.709 $\to$ .803) and \texttt{Gemini-4-Argon} by +6.5 points (.761 $\to$ .826), compressing the visual gap from 5.2 to 2.3 points (and from 4.1 to 1.1 points on the seven core visual criteria). Across all 10 audio criteria, it lifts \texttt{Qwen-3.8-Omni-Flash} by +9.3 points (.747 $\to$ .840, from .663 on Lip-Sync Synchronization to .910 on Active-Speaker Alignment) and \texttt{Gemini-4-Argon} by +10.2 points (.707 $\to$ .809). Zero-shot MLLMs fail on omni evaluation mainly because single-call prompting entangles search, tools, and policy inside one overloaded context.

\begin{table*}[t]
\centering\small
\caption{\textbf{Training-free cross-backbone evaluation across all 21 criteria inside \critic{} (\cref{sec:framework:validation}).} Video-level violation-detection F1 (higher is better) across all 11 visual and 10 audio criteria. For the Qwen column, we evaluate \texttt{Qwen-3.8-Flash} on the 11 visual criteria and \texttt{Qwen-3.8-Omni-Flash} on the 10 audio criteria; the Gemini column uses uniform 24\,fps video-mode \texttt{Gemini-4-Argon}. In the \texttt{direct} baseline, both backbones share the exact same prompt, finely tuned against official evaluation rubrics and augmented with multimodal few-shot demonstrations. In both +\critic{} columns, each backbone is evolved via controlled RSI to convergence. Across all 11 visual criteria, \critic{} lifts F1 by +9.3 points on \texttt{Qwen-3.8-Flash} (.709 $\to$ .803) and +6.5 points on \texttt{Gemini-4-Argon} (.761 $\to$ .826), compressing the visual cross-backbone gap from 5.2 to 2.3 points; across all 10 audio criteria, it lifts F1 by +9.3 on \texttt{Qwen-3.8-Omni-Flash} (.747 $\to$ .840) and +10.2 on \texttt{Gemini-4-Argon} (.707 $\to$ .809).}
\label{tab:training-free}
\setlength{\tabcolsep}{4.6pt}
\begingroup\setbox0=\hbox{%
\begin{tabular}{ll l rrr rrr}
\toprule
\multirow{2}{*}{Modality} & \multirow{2}{*}{Evaluation Dimension} & \multirow{2}{*}{Criterion} & \multicolumn{3}{c}{\raisebox{-1.6pt}{\includegraphics[height=9.2pt]{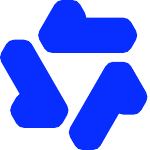}}\hspace{2.5pt}\texttt{Qwen-3.8-Flash/Omni-Flash}} & \multicolumn{3}{c}{\raisebox{-1.6pt}{\includegraphics[height=9.2pt]{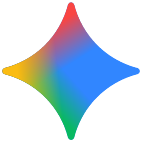}}\hspace{2.5pt}\texttt{Gemini-4-Argon}} \\
\cmidrule(lr){4-6}\cmidrule(lr){7-9}
 & & & direct & +\critic{} & $\Delta$ & direct & +\critic{} & $\Delta$ \\
\midrule
\multirow{11}{*}{\textbf{Video (11)}}
 & \multirow{4}{*}{Instruction Adherence}
   & Action Adherence & .800 & .923 & \textcolor{gainpos}{+12.3} & .848 & \textbf{.937} & \textcolor{gainpos}{+8.9} \\
 & & Multi-Shot Adherence & .764 & .885 & \textcolor{gainpos}{+12.1} & .808 & \textbf{.891} & \textcolor{gainpos}{+8.3} \\
 & & Camera-Motion Adherence & .755 & .862 & \textcolor{gainpos}{+10.7} & .802 & \textbf{.867} & \textcolor{gainpos}{+6.5} \\
 & & Subject Adherence & .731 & \textbf{.782} & \textcolor{gainpos}{+5.1} & .729 & .774 & \textcolor{gainpos}{+4.5} \\
\cmidrule(lr){2-9}
 & \multirow{3}{*}{Consistency}
   & Cross-Shot Consistency & .648 & .771 & \textcolor{gainpos}{+12.3} & .716 & \textbf{.803} & \textcolor{gainpos}{+8.7} \\
 & & Reference-Video Consistency & .665 & .761 & \textcolor{gainpos}{+9.6} & .715 & \textbf{.789} & \textcolor{gainpos}{+7.4} \\
 & & Reference-Image Consistency & .671 & .741 & \textcolor{gainpos}{+7.0} & .724 & \textbf{.779} & \textcolor{gainpos}{+5.5} \\
\cmidrule(lr){2-9}
 & \multirow{3}{*}{Motion Quality}
   & Motion Stability & .675 & \textbf{.823} & \textcolor{gainpos}{+14.8} & .753 & .821 & \textcolor{gainpos}{+6.8} \\
 & & Physical Plausibility & .555 & .641 & \textcolor{gainpos}{+8.6} & .655 & \textbf{.736} & \textcolor{gainpos}{+8.1} \\
 & & Anatomical Integrity & .718 & .795 & \textcolor{gainpos}{+7.7} & .778 & \textbf{.819} & \textcolor{gainpos}{+4.1} \\
\cmidrule(lr){2-9}
 & Visual Quality
   & Text Legibility & .822 & .847 & \textcolor{gainpos}{+2.5} & .844 & \textbf{.868} & \textcolor{gainpos}{+2.4} \\
\midrule
\rowcolor{rowhi}\multicolumn{3}{l}{\textbf{Video Mean (all 11)}} & .709 & .803 & \textcolor{gainpos}{\textbf{+9.3}} & .761 & \textbf{.826} & \textcolor{gainpos}{\textbf{+6.5}} \\
\midrule
\multirow{10}{*}{\textbf{Audio (10)}}
 & \multirow{8}{*}{Audio Instruction Adherence}
   & Dialogue Adherence & .858 & .889 & \textcolor{gainpos}{+3.1} & .872 & \textbf{.900} & \textcolor{gainpos}{+2.8} \\
 & & Music Adherence & .780 & \textbf{.879} & \textcolor{gainpos}{+9.9} & .702 & .804 & \textcolor{gainpos}{+10.2} \\
 & & SFX Adherence & .754 & \textbf{.816} & \textcolor{gainpos}{+6.2} & .674 & .739 & \textcolor{gainpos}{+6.5} \\
 & & Audio-Visual Adherence & .776 & \textbf{.851} & \textcolor{gainpos}{+7.5} & .699 & .775 & \textcolor{gainpos}{+7.6} \\
 & & Voice Attribute Accuracy & .680 & \textbf{.775} & \textcolor{gainpos}{+9.5} & .636 & .760 & \textcolor{gainpos}{+12.4} \\
 & & Language \& Dialect Accuracy & .843 & .869 & \textcolor{gainpos}{+2.6} & .878 & \textbf{.907} & \textcolor{gainpos}{+2.9} \\
 & & Speaker Attribution & .815 & .882 & \textcolor{gainpos}{+6.7} & .833 & \textbf{.902} & \textcolor{gainpos}{+6.9} \\
 & & Multi-Shot Audio Continuity & .730 & \textbf{.870} & \textcolor{gainpos}{+14.0} & .666 & .829 & \textcolor{gainpos}{+16.3} \\
\cmidrule(lr){2-9}
 & \multirow{2}{*}{Audio-Visual Synchronization}
   & Active-Speaker Alignment & .742 & \textbf{.910} & \textcolor{gainpos}{+16.8} & .642 & .813 & \textcolor{gainpos}{+17.1} \\
 & & Lip-Sync Synchronization & .495 & \textbf{.663} & \textcolor{gainpos}{+16.8} & .468 & .659 & \textcolor{gainpos}{+19.1} \\
\midrule
\rowcolor{rowhi}\multicolumn{3}{l}{\textbf{Audio Mean (all 10)}} & .747 & \textbf{.840} & \textcolor{gainpos}{\textbf{+9.3}} & .707 & .809 & \textcolor{gainpos}{\textbf{+10.2}} \\
\midrule
\rowcolor{rowhi}\multicolumn{3}{l}{\textbf{Overall Mean (all 21)}} & .727 & \textbf{.821} & \textcolor{gainpos}{\textbf{+9.3}} & .735 & .818 & \textcolor{gainpos}{\textbf{+8.2}} \\
\bottomrule
\end{tabular}%
}
\ifdim\wd0>\linewidth\resizebox{\linewidth}{!}{\usebox0}\else\usebox0\fi\endgroup
\end{table*}

\paragraph{Controlled Instruction Adherence ablations.}
Following the single-variable $(\theta, H)$ protocol (\cref{sec:benchmark:formulation}), \cref{tab:harness-ablation} isolates context extraction, routing, and sequential recall--verification on the four Instruction Adherence criteria inside fixed \texttt{Qwen-3.8-Flash}:
\begin{itemize}\setlength{\itemsep}{2pt}
  \item \textbf{Agentic context extraction and routing (\cref{tab:harness-ablation}a).} Letting the visual captioner see the prompt $P$ induces priming bias and drops F1 from .848 to .801 ($-4.7$); skipping structured checklist decomposition drops F1 to .808 ($-4.0$). Merging the four prompt/reference-anchored Instruction Adherence criteria stays within 1.5 points of four isolated per-criterion runs anchored to \cref{tab:training-free} (.848 vs.\ .863) while cutting calls per clip from 14.8 to 4.2.
  \item \textbf{Sequential recall, verification, and tools (\cref{tab:harness-ablation}b).} Stepping up from a four-criterion joint single call (.638 F1, .34 t-IoU, .18 s-IoU) to two-step uncropped verification at low fps (.754, $+11.6$), adding RoI crops and specialist tools (.786, $+3.2$; s-IoU $.21 \to .42$), and enabling per-criterion recall frame rates (.848, $+6.2$) confirms that each orthogonal stage resolves a distinct localization or perceptual bottleneck.
\end{itemize}

\begin{table}[t]
\centering\small
\caption{\textbf{Controlled Instruction Adherence ablations on \critic{} (\cref{sec:framework:validation}).} Fixed backbone (\texttt{Qwen-3.8-Flash}) over the four Instruction Adherence criteria (200 clips/criterion). $^*$Baseline merges all four prompt/reference-anchored criteria into one partition ($1\times$ video encoding, matching \cref{fig:scaling}b); isolated per-criterion runs anchor to the four-criterion \texttt{Qwen-3.8-Flash} +\critic{} mean (.863) in \cref{tab:training-free}. Note that \texttt{Joint single call} in (b) scores all four criteria in one overloaded prompt while jointly predicting spans, boxes, and verdicts, making it strictly harder than the tuned single-criterion video-level \texttt{direct} baseline in \cref{tab:training-free} (.763 mean). All F1, P, and R entries are macro-averaged across the four criteria (so mean F1 is not the harmonic mean of rounded mean P and R). Bold indicates column-best values; green shading marks the deployed merged configuration.}
\label{tab:harness-ablation}
\setlength{\tabcolsep}{7.5pt}
\renewcommand{\arraystretch}{1.14}
\begingroup\setbox0=\hbox{%
\begin{tabular}{l rrrrr}
\toprule
Configuration & F1\up & P / R & t-IoU\up & s-IoU\up & Calls / clip\down \\
\midrule
\rowcolor{rowhi}\textbf{Full \critic{} (4-criteria merged partition)}$^*$ & .848 & .88 / .83 & .61 & .45 & 4.2 \\
\midrule
\multicolumn{6}{l}{\textbf{(a) Agentic Context Extraction \& Routing (\cref{sec:framework:master})}} \\
$-$ unprimed caption (caption sees prompt $P$) & .801 & .77 / .84 & .57 & .42 & 4.2 \\
$-$ structured checklist (raw prompt $P$) & .808 & .83 / .79 & .56 & .40 & 4.2 \\
\quad vs.\ 4 isolated per-criterion runs (no merge) & \textbf{.863} & .90 / .84 & \textbf{.63} & \textbf{.46} & 14.8 \\
\midrule
\multicolumn{6}{l}{\textbf{(b) Two-Step Recall, Verify \& Tools (\cref{sec:framework:recall}--\cref{sec:framework:verifier}, step-by-step)}} \\
Joint single call (all 4 criteria, span + box + verdict) & .638 & .65 / .62 & .34 & .18 & \textbf{1.0} \\
$+$ two-step verify (raw frames, low-fps) & .754 & .78 / .73 & .52 & .21 & 3.8 \\
$+$ RoI crop \& tools (\texttt{TransNetV2} / resample) & .786 & .82 / .76 & .55 & .42 & 4.2 \\
$+$ per-criterion fps (vs.\ uniform low-fps) & .848 & .88 / .83 & .61 & .45 & 4.2 \\
\bottomrule
\end{tabular}%
}
\ifdim\wd0>\linewidth\resizebox{\linewidth}{!}{\usebox0}\else\usebox0\fi\endgroup
\end{table}

\begin{figure}[t]
  \centering
  \includegraphics[width=0.94\linewidth]{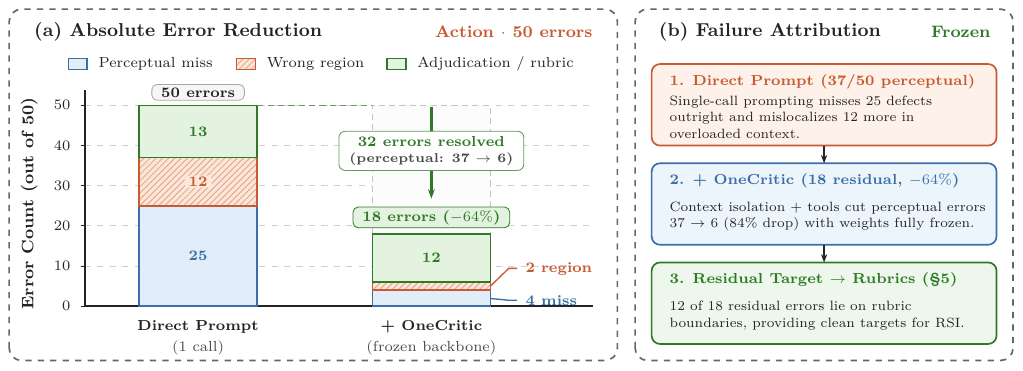}
  \caption{\textbf{First-failing-step error attribution across 50 Action Adherence errors.} (a)~Absolute error counts (0--50) comparing single-call direct prompting against frozen \critic{} (\texttt{Qwen-3.8-Flash}) on the same 50 difficult cases. (b)~How harness isolation clears perceptual bottlenecks and concentrates residuals on editable rubric boundaries (\cref{sec:rsi}).}
  \label{fig:error-shift}
\end{figure}

\paragraph{Error attribution on 50 Action Adherence cases.}
\Cref{fig:error-shift} visualizes first-failing-step attribution over 50 difficult Action Adherence errors made by single-call direct prompting on \texttt{Qwen-3.8-Flash}, serving as a failure-mode diagnostic alongside the full 200-clip net F1 gain in \cref{tab:training-free}. Under direct prompting, 37 of the 50 errors (74\%) stem from perceptual failure (25 never proposed, 12 wrong region). Evaluating the same 50 clips inside frozen \critic{} eliminates 32 errors overall ($50 \to 18$, $-64\%$) and cuts perceptual failures from 37 down to 6 (4 missed, 2 wrong region). Because 12 of the 18 remaining errors concentrate on adjudication and rubric boundaries rather than missed pixels, the residual bottleneck becomes cleanly attributable to editable harness assets (\cref{sec:rsi}).

\FloatBarrier

\NeedspaceGuard{6\baselineskip}\section{Controlled Harness Evolution via Recursive Self-Improvement}
\label{sec:rsi}

Even within a well-structured evaluation harness, bottlenecks emerge as rubrics, tool calls, and partition routing interact across failure modes. This section explains how \critic{} evolves its harness assets (leaving model weights fixed) through controlled recursive self-improvement (RSI): separating editable infrastructure and control boundaries (\cref{sec:rsi:infra}), running a dual-sandbox closed-loop evolution cycle (\cref{sec:rsi:loop}), and presenting structural and quantitative findings (\cref{sec:rsi:casestudy}).

\subsection{Decoupled Harness Infrastructure and Control Boundaries}
\label{sec:rsi:infra}

\paragraph{Four-layer role separation and fast/slow \texttt{env} assets.}
Allowing an automated optimizer to modify its own harness requires clear boundaries between execution, editable knowledge, and evaluation gating (\cref{fig:scaling}a). We separate \critic{} into four layers:
\begin{itemize}\setlength{\itemsep}{2pt}
  \item \textbf{\texttt{env} (capability vs.\ boundary sub-layers).} Tools and policy rubrics evolve at different frequencies and fail for different reasons, so \texttt{env} splits into two sub-layers. The \textbf{slow capability layer} holds external specialists, measurement scripts, and \texttt{skill} SOPs edited infrequently to close perceptual blind spots. The \textbf{fast boundary layer} holds criterion rubrics, multimodal few-shot demonstrations, and adjudicated edge-case memory edited frequently to calibrate decision thresholds (the scaffolding later compressed by post-RL RSI in \cref{sec:coevolution:loop}).
  \item \textbf{\texttt{policy} (hard control plane).} Runtime-enforced orchestration rules govern inter-call topology and compute allocation: partition merges and splits, backbone cascade and escalation (routing routine clips to lightweight models and escalating uncertain cases), adaptive fps allocation, $s \ge 2$ early-exit short-circuiting for data filtering, tool-signal precondition gating (skipping lip-sync when VAD detects zero speech or cross-shot checks on single-shot clips), bounded retries, and timeout fallbacks.
  \item \textbf{\texttt{infra} (criterion-agnostic execution substrate).} Four capabilities support serving and evolution: (1)~request-fingerprinted caching with a cache-bypass switch for evaluation; (2)~commit-bound execution traces linking every trajectory to Git hashes, asset versions, decoding parameters, and token/latency logs (serving RSI attribution and \cref{sec:coevolution} RL); (3)~isolated tool sandboxes for heavy media workers (\texttt{ffmpeg}, \texttt{TransNetV2}, \texttt{HTDemucs}, optical flow) with concurrency and timeout control; and (4)~per-stage runtime telemetry (\texttt{Calls/clip}, token cost, latency, tool failure rate) feeding back into \texttt{policy} and \texttt{evolve}.
  \item \textbf{\texttt{evolve} (outer optimizer in Sandbox~A).} Isolated from held-out evaluation clips, \texttt{evolve} performs five functions: first-failing-step error clustering, five-part falsifiable hypothesis generation with single-axis prechecks, a failure ledger (Taboo List) with commit-level rollback, bidirectional optimization (adding tools/rubrics under frozen backbones vs.\ compressing queries and redundant calls after RL), and proposing \texttt{skill} $\to$ \texttt{policy} hardening.
\end{itemize}

\begin{table}[t]
\centering\small
\caption{\textbf{Boundary between hard orchestration (\texttt{policy}) and soft procedural guidance (\texttt{skill} inside \texttt{env}).} Stable, semantics-free rules originate in \texttt{skill} and harden into \texttt{policy} once verified on trajectories.}
\label{tab:policy-skill}
\setlength{\tabcolsep}{10pt}
\renewcommand{\arraystretch}{1.34}
\begin{tabular}{@{}>{\bfseries}p{2.35cm} >{\raggedright\arraybackslash}p{6.25cm} >{\raggedright\arraybackslash}p{6.25cm}@{}}
\toprule
Dimension & \textbf{\texttt{policy}} \hfill{\footnotesize\textcolor{black!60}{(Control Plane $\cdot$ Hard)}} & \textbf{\texttt{skill}} \hfill{\footnotesize\textcolor{black!60}{(Inside \texttt{env} $\cdot$ Soft SOP)}} \\
\midrule
Carrier & Orchestration code and YAML configuration & Textual SOPs and tool manuals read by the agent \\
\rowcolor{black!2}
Executor & Harness runtime (100\% enforced) & MLLM agent (probabilistic adherence) \\
Scope & Inter-call: partition topology, compute budget, escalation & Intra-call: visual/audio inspection and tool invocation \\
\rowcolor{black!2}
Token Savings & Yes --- skips launching unnecessary model calls & No --- agent must read \texttt{skill} and media first \\
Examples & Partition merge/split, backbone cascade, adaptive fps quota, $s{\ge}2$ early-exit, VAD/cut-signal skip, timeout fallback & Cue-triggered OCR vs.\ optical-flow choice, RoI crop zoom tuning, resolving tool--vision conflicts \\
\bottomrule
\end{tabular}
\end{table}

\paragraph{Boundary between \texttt{policy} and \texttt{skill}, and \texttt{skill} $\to$ \texttt{policy} hardening.}
Because an MLLM reading \texttt{skill} SOPs can also decide intra-call actions (e.g., enlarging a crop or invoking OCR), \critic{} enforces a strict boundary based on who executes the rule and at what scope (\cref{tab:policy-skill}): rules that require multimodal understanding stay in \texttt{skill}, whereas inter-call topology, model escalation, budget caps, and precondition skips driven by unambiguous tool signals (e.g., zero speech from \texttt{Silero VAD} or zero cuts from \texttt{TransNetV2}) belong in \texttt{policy}. Rather than competing, the two layers form an evolutionary pipeline: new long-tail heuristics start in \texttt{skill} for low-cost trial, and once trajectory logs confirm high stability without semantic ambiguity, \texttt{evolve} proposes hardening the rule into runtime-enforced \texttt{policy} code, eliminating \texttt{skill}-reading tokens and superfluous model calls.

\paragraph{Orthogonal search space and evolution constraints.}
To isolate causal effects, each evolution round modifies only one orthogonal axis: (1)~partition splits, merges, or routing rules in \texttt{policy}; (2)~specialists or \texttt{skill} documents in slow \texttt{env}; or (3)~verification rubrics in fast \texttt{env}. Throughout an evolution run, the evidence representation (\cref{eq:evidence}), evaluation metric, and frozen benchmark clips remain locked: \texttt{evolve} may never drop hard clips, leak gold labels into runtime inputs, or add per-sample patches.

\subsection{Dual-Sandbox Closed-Loop Evolution}
\label{sec:rsi:loop}

\paragraph{First-failing-step diagnosis and falsifiable hypotheses.}
Each RSI round begins with trajectory-level attribution over commit-bound runs, tracing every wrong verdict to the earliest failing component. Recurring false positives on exemption boundaries implicate fast-\texttt{env} rubric phrasing. Correctly localized spans with blurry crops or missing readings implicate slow-\texttt{env} tools, \texttt{skill} manuals, or local resampling. Unproposed defects implicate \texttt{policy} routing, partition overload, or recall coverage (evidence collection simply gathers verified records and needs no attribution). Before editing any asset, \texttt{evolve} logs a falsifiable five-part hypothesis (dominant loss locus, target asset class, causal mechanism, expected metric gain, and call/latency trade-off) and filters out previously falsified ideas via the Taboo List.

\paragraph{Dual-sandbox isolation and cache-free A/B gating.}
To prevent benchmark overfitting and rubric hacking, we decouple evolution into two isolated sandboxes (\cref{fig:protocol}a--b). The \textbf{Student-Rollout} sandbox (Sandbox~A) operates exclusively on the training split to diagnose trajectories and propose single-axis Git commits. Only high-confidence candidates are submitted to the \textbf{Teacher-Verifier} sandbox (Sandbox~B), which holds the frozen evaluation split in isolation, disables upstream cache reuse so end-to-end gains cannot be inflated, and runs paired A/B evaluation under variance gating. Accepted candidates become the next parent commit, rejected ones enter the Taboo List, and onboarding any new criterion follows the exact same loop.

\subsection{Empirical Findings: Structural Routing and Criterion Progression}
\label{sec:rsi:casestudy}

\begin{figure*}[t]
\centering
\includegraphics[width=\linewidth]{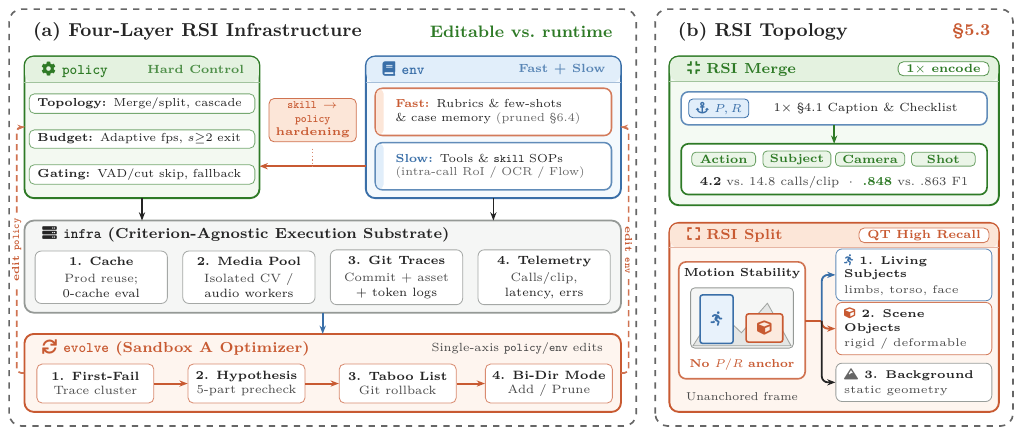}
\caption{\textbf{Four-layer RSI infrastructure and structural routing outcomes (\cref{sec:rsi:infra,sec:rsi:casestudy}).} (a)~Role separation across \texttt{policy}, fast/slow \texttt{env}, \texttt{infra}, and \texttt{evolve}, with \texttt{skill} $\to$ \texttt{policy} hardening. (b)~Dynamic topology outcomes: merging anchor-aligned criteria for $1\times$ encoding vs.\ splitting unanchored Motion Stability under strict QT budgets.}
\label{fig:scaling}
\end{figure*}

\paragraph{Dynamic granularity routing: RSI Merge and RSI Split.}
Because partition topology is an editable \texttt{policy} asset instead of hard-coded plumbing, controlled RSI navigates the cost--accuracy trade-off between $N$ isolated per-criterion runs (high redundant encoding) and an overloaded monolithic context (attention dilution; compare \cref{tab:harness-ablation}b against \cref{tab:training-free}) as a function of perceptual anchoring and compute budgets (\cref{fig:scaling}b):
\begin{itemize}\setlength{\itemsep}{2pt}
  \item \textbf{RSI Merge (shared-anchor consolidation).} Criteria anchored by the same prompt checklist $P$ and reference assets $R$ consume the same structured captions from \cref{sec:framework:master}. In production RSI, \texttt{evolve} consolidates Action, Subject, Camera-Motion, and Multi-Shot Adherence into one merged partition, staying close to isolated per-criterion F1 (.848 vs.\ .863) while cutting calls per clip from 14.8 to 4.2.
  \item \textbf{RSI Split (unanchored high-complexity decomposition).} Conversely, under strict Quality-Tuning (QT) curation targets where extra compute is acceptable, RSI decomposes overloaded criteria lacking explicit query anchors. Whereas instruction adherence restricts attention to prompt- or reference-anchored entities, Motion Stability has no query anchor: collapse can strike living subjects (limbs, torso, face), rigid or deformable objects, or background geometry anywhere in the frame. RSI therefore splits Motion Stability into three isolated entity-anchored sub-partitions (living subjects, scene objects, background), routing each to targeted spatio-temporal recall and verification.
\end{itemize}

\begin{figure*}[t]
\centering
\includegraphics[width=\linewidth]{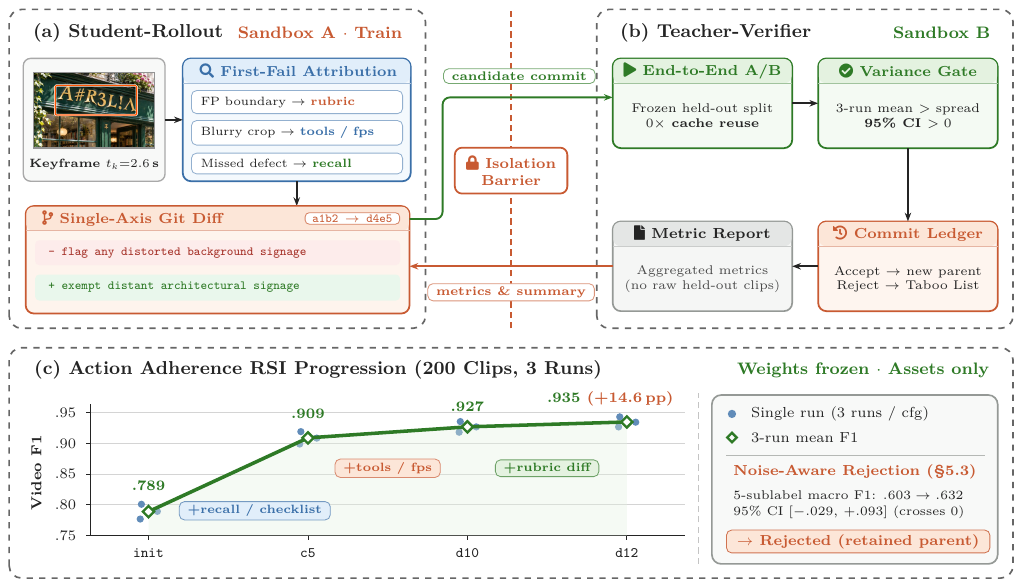}
\caption{\textbf{Dual-sandbox evolution and criterion progression (\cref{sec:rsi:loop,sec:rsi:casestudy}).} (a--b)~Sandbox~A proposes single-axis commits from training trajectories; Sandbox~B runs cache-free A/B gating on frozen clips. (c)~On 200 Action Adherence clips, frozen-weight RSI lifts three-run mean F1 from .789 to .935 (+14.6\,pp).}
\label{fig:protocol}
\end{figure*}

\paragraph{Iterative progression and noise-aware rejection.}
\Cref{fig:protocol}c reports controlled RSI under $(\theta_{\mathrm{frozen}}, H_0 \to H_{\mathrm{RSI}})$ on 200 Action Adherence development clips (107 positive, higher prevalence than the 18.5\%--40\% frozen evaluation benchmarks). Across accepted rounds, three-run mean video F1 rises from .789 to .935 (\texttt{c5}: .909, \texttt{d10}: .927, \texttt{d12}: .935). In a subsequent five-sublabel macro-F1 run requiring $> .04$ gain, a 95\% confidence interval strictly above zero, and no precision/recall drop, the top candidate improved from .603 to .632; because its $+.029$ gain had a 95\% interval of $[-.029, +.093]$, Sandbox~B rejected the edit and retained the parent configuration. Generalization of repeated development rounds to fresh held-out clips remains an open check (\cref{sec:conclusion}).
\NeedspaceGuard{6\baselineskip}\section{Model--Harness Co-Evolution via Verifiable RL}
\label{sec:coevolution}

\begin{figure*}[t]
\centering
\includegraphics[width=\linewidth]{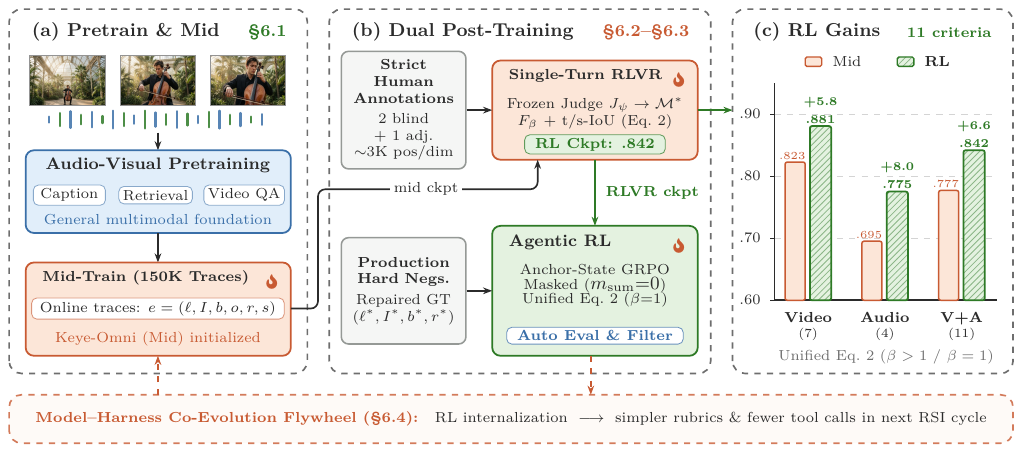}
\caption{\textbf{Model--harness co-evolution pipeline (\cref{sec:coevolution}).} (a)~Foundation pretraining and mid-training over 150K harness execution trajectories initialize grounded evidence priors. (b)~Post-training combines strict-human RLVR ($\beta > 1$) and production Agentic RL ($\beta = 1$) under one unified reward (\cref{eq:rlvr}). (c)~Measured RL F1 gains over \texttt{Keye-Omni (Mid)} across 7 visual, 4 audio, and all 11 RL-trained criteria (\cref{tab:main}). Bottom: RL internalization closes the flywheel by enabling leaner rubrics and fewer tool calls in subsequent RSI cycles (\cref{sec:coevolution:loop}).}
\label{fig:pipeline}
\end{figure*}

While \critic{} operates directly on closed frontier backbones, industrial deployment requires turning our multimodal foundation model, Keye-Omni, into a dedicated evaluation backbone inside the same \critic{} harness (\cref{fig:pipeline}). Rather than training a standalone classifier in isolation, we initialize structured harness priors during mid-training (\cref{sec:coevolution:mid}), raise perceptual grounding via single-turn spatio-temporal RLVR (\cref{sec:coevolution:rlvr}), align deployment tolerances via end-to-end Agentic RL under the same unified reward (\cref{sec:coevolution:agentic}), and simplify the harness in subsequent RSI cycles (\cref{sec:coevolution:loop}).

\subsection{Mid-Training Initialization with Harness Trajectories}
\label{sec:coevolution:mid}

\paragraph{Audio-visual perception and trajectory internalization.}
Pretraining establishes broad visual and acoustic vocabulary across varied clip lengths, while mid-training incorporates 150K \critic{} harness trajectories alongside general multimodal data. Mixing these trajectories directly into mid-training warms up structured tool use, the grounded evidence format (\cref{eq:evidence}), and coarse spatio-temporal localization priors without bespoke per-label heads. This produces the \texttt{Keye-Omni (Mid)} checkpoint used as the starting point for verifiable reinforcement learning.

\subsection{Single-Turn RLVR for Grounded Perception}
\label{sec:coevolution:rlvr}

\begin{figure*}[t]
\centering
\includegraphics[width=\linewidth]{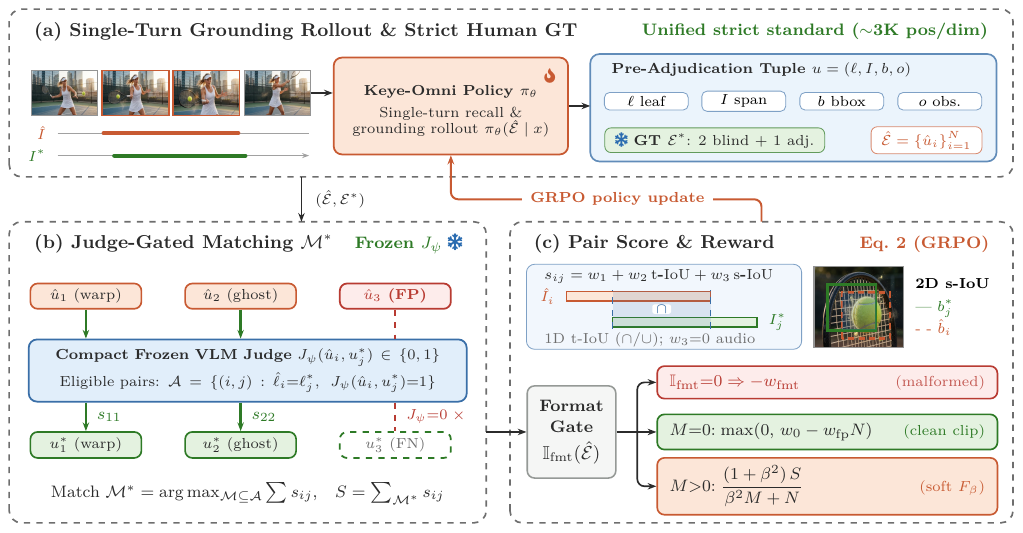}
\caption{\textbf{Single-turn spatio-temporal RLVR (\cref{eq:rlvr}).} (a)~Rollouts predict pre-adjudication tuples $u=(\ell, I, b, o)$ against strict annotations $\mathcal{E}^*$. (b)~Frozen judge $J_\psi$ gates candidate pairs $\mathcal{A}$ before one-to-one matching $\mathcal{M}^*$. (c)~Pair quality scores $s_{ij}$ combine semantics with t-IoU and s-IoU for zero-safe GRPO optimization.}
\label{fig:rlvr}
\end{figure*}

\paragraph{Task formulation and strict human annotations.}
We formulate single-turn RLVR~\citep{deepseekai2025deepseekr1,shao2024deepseekmath} as structured set prediction and spatio-temporal grounding over the leaf-label taxonomy $\mathcal{L}$ (\cref{fig:rlvr}). Given $x = (V, P, R)$, policy $\pi_\theta(\hat{\mathcal{E}} \mid x)$ outputs pre-adjudication items $\hat{\mathcal{E}} = \{\hat{u}_i\}_{i=1}^{N}$, where each $u = (\ell, I, b, o)$ retains the policy-independent fields of \cref{eq:evidence} ($b = \varnothing$ for audio-only or clip-global defects). Ground truth $\mathcal{E}^* = \{u_j^*\}_{j=1}^{M}$ comes from unified strict human annotations (two-annotator blind labeling plus independent adjudication, $\sim$3K positive clips per target dimension plus verified clean negatives).

\paragraph{Semantic judge matching and unified grounding reward.}
To avoid penalizing valid defect paraphrases, a frozen VLM judge $J_\psi(\hat{u}_i, u_j^*) \in \{0,1\}$ (\texttt{Qwen-3.8-27B}) gates leaf-matched candidate pairs $\mathcal{A} = \{(i, j) : \hat{\ell}_i = \ell_j^*,\, J_\psi(\hat{u}_i, u_j^*) = 1\}$, verifying that both items refer to the same subject, region, and physical defect. Each eligible pair receives a pair quality score $s_{ij} = w_1 + w_2\,\mathrm{t\text{-}IoU}(\hat{I}_i, I_j^*) + w_3\,\mathrm{s\text{-}IoU}(\hat{b}_i, b_j^*) \in [0, 1]$ ($w_1{+}w_2{+}w_3{=}1$; $w_3{=}0$ on audio), and maximum-weight one-to-one matching yields total matched quality $S = \sum_{(i,j)\in\mathcal{M}^*} s_{ij}$. Combining format gating $\mathbb{I}_{\text{fmt}}(\hat{\mathcal{E}})$ (with invalid-format penalty $w_{\text{fmt}} > 0$), clean-clip reward $w_0$ with per-item false-positive penalty $w_{\text{fp}} > 0$, and recall-weighted soft $F_\beta$ (substituting $P_{\text{soft}}{=}S/N$ and $R_{\text{soft}}{=}S/M$ into $F_\beta$, remaining zero-safe at $N{=}0$) defines our unified reward:
\begin{equation}
  \label{eq:rlvr}
  R_{\text{RLVR}}(\hat{\mathcal{E}}, \mathcal{E}^*; \beta) = \mathbb{I}_{\text{fmt}}(\hat{\mathcal{E}}) \cdot \left[ \mathbb{I}[M = 0]\,\max\big(0,\, w_0 - w_{\text{fp}} N\big) + \mathbb{I}[M > 0]\,\frac{(1 + \beta^2)\, S}{\beta^2 M + N} \right] - \big(1 - \mathbb{I}_{\text{fmt}}(\hat{\mathcal{E}})\big)\, w_{\text{fmt}}.
\end{equation}
During single-turn RLVR, setting $\beta > 1$ prioritizes perceptual recall and spatio-temporal grounding under strict human standards while leaving deployment leniency adjustable through the verification rubric.

\paragraph{Representative RL evaluation across visual and audio criteria.}
Holding the deployed harness $H^* \equiv H_{\mathrm{RSI}}^{\mathrm{mid}}$ fixed (\cref{sec:benchmark:formulation}), \cref{tab:main} reports measured leaderboard F1 across all 11 RL-trained criteria, comparing \texttt{Keye-Omni (Mid)} against \texttt{Keye-Omni (RL)}. Relative to mid-training, RLVR lifts the seven visual criteria by +5.8 points (.823 $\to$ .881) and the four audio criteria by +8.0 points (.695 $\to$ .775), raising the 11-criterion overall mean from .777 to .842 (+6.6 points). The largest gains appear on fine-grained entity, reference-matching, and acoustic-synchronization criteria: Subject Adherence (+14.8), Lip-Sync Synchronization (+12.9), Reference-Image Consistency (+11.2), and Voice Attribute Accuracy (+9.4). On the same seven frozen visual benchmarks as \cref{tab:training-free}, \texttt{Keye-Omni (RL)} (.881) surpasses \texttt{Gemini-4-Argon} +\critic{} (.848) by +3.3 points (and \texttt{Qwen-3.8-Flash} +\critic{} at .838 by +4.3 points); only Camera-Motion Adherence dips slightly ($-$2.0, .894 $\to$ .874) while remaining above closed-backbone performance (.867). Verifiable spatio-temporal rewards sharpen localized perception inside the unified harness, while Motion Stability and Lip-Sync Synchronization remain the hardest regimes for both models and human annotators.

\begin{table*}[t]
\centering\small
\caption{\textbf{Representative RL evaluation across visual and audio criteria (\cref{sec:benchmark:formulation,sec:coevolution:rlvr}).} Video-level violation-detection F1 inside the locked deployed harness $H^*$, comparing the mid-training checkpoint \texttt{Keye-Omni (Mid)} against the post-trained \texttt{Keye-Omni (RL)} checkpoint across all 11 RL-trained criteria (7 visual and 4 audio, marked~$^\star$; criteria not trained in this RL round are omitted).}
\label{tab:main}
\setlength{\tabcolsep}{7.2pt}
\begingroup\setbox0=\hbox{%
\begin{tabular}{ll l rrr}
\toprule
Modality & Evaluation Dimension & Criterion & \texttt{Keye-Omni (Mid)} & \texttt{Keye-Omni (RL)} & $\Delta$ \\
\midrule
\multirow{7}{*}{\textbf{Video (7)}}
 & \multirow{4}{*}{Instruction Adherence}
   & Action Adherence$^\star$ & .918 & \textbf{.948} & \textcolor{gainpos}{+3.0} \\
 & & Multi-Shot Adherence$^\star$ & .877 & \textbf{.918} & \textcolor{gainpos}{+4.1} \\
 & & Camera-Motion Adherence$^\star$ & \textbf{.894} & .874 & \textcolor{black!55}{$-$2.0} \\
 & & Subject Adherence$^\star$ & .725 & \textbf{.873} & \textcolor{gainpos}{+14.8} \\
\cmidrule(lr){2-6}
 & Consistency
   & Reference-Image Consistency$^\star$ & .723 & \textbf{.835} & \textcolor{gainpos}{+11.2} \\
\cmidrule(lr){2-6}
 & Motion Quality
   & Motion Stability$^\star$ & .772 & \textbf{.842} & \textcolor{gainpos}{+7.0} \\
\cmidrule(lr){2-6}
 & Visual Quality
   & Text Legibility$^\star$ & .853 & \textbf{.876} & \textcolor{gainpos}{+2.3} \\
\midrule
\rowcolor{rowhi}\multicolumn{3}{l}{\textbf{Video Mean (7 RL criteria)}} & .823 & \textbf{.881} & \textcolor{gainpos}{\textbf{+5.8}} \\
\midrule
\multirow{4}{*}{\textbf{Audio (4)}}
 & \multirow{2}{*}{Audio Instruction Adherence}
   & Dialogue Adherence$^\star$ & .820 & \textbf{.899} & \textcolor{gainpos}{+7.9} \\
 & & Voice Attribute Accuracy$^\star$ & .704 & \textbf{.798} & \textcolor{gainpos}{+9.4} \\
\cmidrule(lr){2-6}
 & \multirow{2}{*}{Audio-Visual Synchronization}
   & Active-Speaker Alignment$^\star$ & .740 & \textbf{.758} & \textcolor{gainpos}{+1.8} \\
 & & Lip-Sync Synchronization$^\star$ & .517 & \textbf{.646} & \textcolor{gainpos}{+12.9} \\
\midrule
\rowcolor{rowhi}\multicolumn{3}{l}{\textbf{Audio Mean (4 RL criteria)}} & .695 & \textbf{.775} & \textcolor{gainpos}{\textbf{+8.0}} \\
\midrule
\rowcolor{rowhi}\multicolumn{3}{l}{\textbf{Overall Mean (11 RL criteria)}} & .777 & \textbf{.842} & \textcolor{gainpos}{\textbf{+6.6}} \\
\bottomrule
\end{tabular}%
}
\ifdim\wd0>\linewidth\resizebox{\linewidth}{!}{\usebox0}\else\usebox0\fi\endgroup
\end{table*}

\begin{figure}[!htb]
  \centering
  \includegraphics[width=\linewidth]{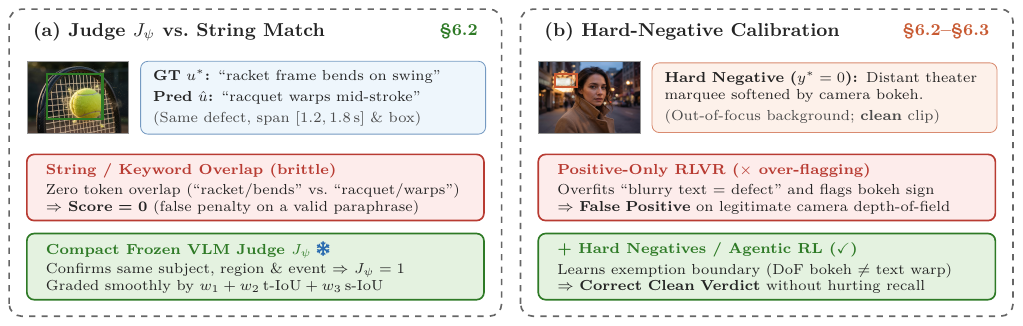}
  \caption{\textbf{Semantic matching and hard-negative calibration (\cref{sec:coevolution:rlvr,sec:coevolution:agentic}).} (a)~Frozen judge $J_\psi$ prevents false zero rewards on paraphrases. (b)~Hard negatives teach exemption boundaries (benign bokeh vs.\ true text distortion).}
  \label{fig:demo-rlvr}
\end{figure}

\subsection{End-to-End Agentic RL Inside the OneCritic Harness}
\label{sec:coevolution:agentic}

\begin{figure}[!htb]
\centering
\includegraphics[width=\linewidth]{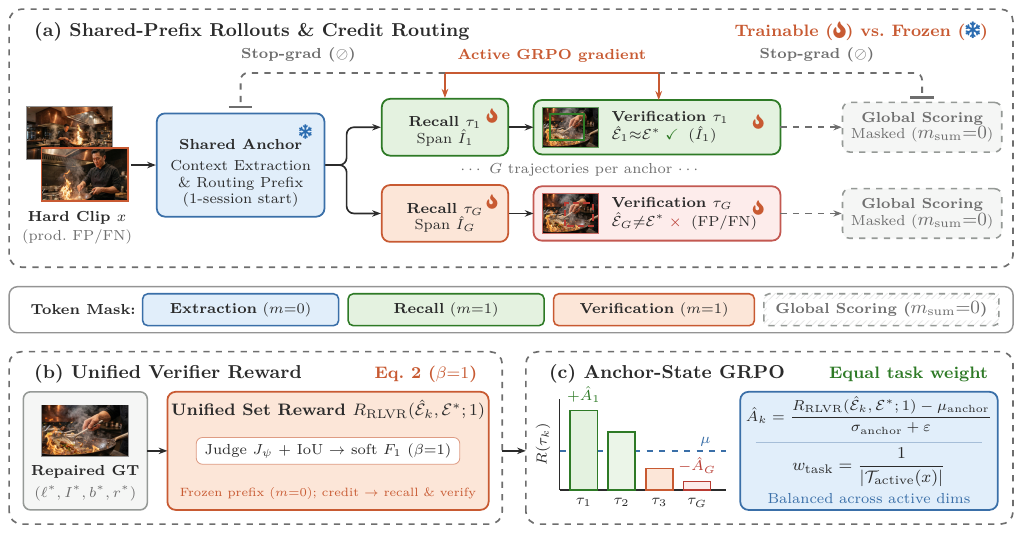}
\caption{\textbf{End-to-end Agentic RL inside \critic{} (\cref{sec:coevolution:agentic}).} (a)~Frozen shared-anchor extraction ($m=0$) branches into $G$ recall and verification rollouts ($m=1$) while masking optional scoring ($m_{\text{sum}}=0$). (b)~Unified set reward (\cref{eq:rlvr}, $\beta=1$) evaluates repaired ground truth with $J_\psi$. (c)~Anchor-state GRPO normalizes advantages with task-equal reweighting.}
\label{fig:agentic_rl}
\end{figure}

\paragraph{Repaired hard negatives, frozen shared anchors, and unified $\beta=1$ reward.}
While single-turn RLVR raises perceptual recall ($\beta > 1$) under strict unified standards, production deployments require aligning harness decisions with application-specific false-positive tolerances (\cref{fig:demo-rlvr}b). Rather than hand-crafting a separate binary reward that invites reward hacking (e.g., matching a coarse interval while misidentifying the defect or exploiting multi-defect clips), we reuse the exact unified reward in \cref{eq:rlvr} with $\beta = 1$ (balanced soft $F_1$) and an elevated clean-clip penalty $w_{\text{fp}}$ over reviewer-repaired ground truth $\mathcal{E}^* = \{(\ell^*, I^*, b^*, r^*)\}$ collected by having reviewers correct pre-filled harness outputs (\cref{sec:benchmark:formulation}). Here $J_\psi$ verifies only whether the predicted physical defect and core justification agree with the repaired entry, ignoring surface phrasing.

\paragraph{Anchor-state GRPO with frozen prefix.}
In each multi-segment rollout (\cref{fig:agentic_rl}), we compute and cache the shared-anchor extraction and routing prefix once and freeze it against gradient updates ($m=0$), branching $G$ downstream rollouts over recall and verification ($m=1$) while masking optional global scoring ($m_{\text{sum}}=0$). Freezing the shared anchor cuts rollout compute and removes upstream extraction noise from group comparisons under GRPO~\citep{shao2024deepseekmath}. Each rollout receives normalized advantage $\hat{A}_k = (R_{\text{RLVR}}(\hat{\mathcal{E}}_k, \mathcal{E}^*; 1) - \mu_{\text{anchor}})/(\sigma_{\text{anchor}} + \varepsilon)$, reweighted by $1/|\mathcal{T}_{\text{active}}(x)|$, where $|\mathcal{T}_{\text{active}}(x)|$ is the number of active criteria on request $x$. Because Agentic RL serves as a production alignment recipe that absorbs deployment false-positive tolerances intentionally diverging from unified strict annotations, unified benchmarking stops at the single-turn RLVR stage (\cref{sec:coevolution:rlvr}, \cref{tab:main}).
\FloatBarrier

\subsection{Iterative Model--Harness Co-Evolution Loop}
\label{sec:coevolution:loop}

\paragraph{Coupling harness RSI and RL training in production.}
Across \critic{}'s lifecycle, controlled harness RSI (\cref{sec:rsi}) and verifiable RL (\cref{sec:coevolution:mid}--\cref{sec:coevolution:agentic}) form a closed two-level flywheel around the same grounded evidence representation (\cref{eq:evidence}):
\begin{enumerate}\setlength{\itemsep}{2pt}
  \item \textbf{Harness-first cold start:} When new evaluation criteria or deployment standards arrive, \critic{} runs immediately on frontier models and refines routing splits, tools, and rubrics via controlled RSI, accumulating structured trajectories.
  \item \textbf{Model internalization inside the harness:} Mid-training trajectory initialization, single-turn RLVR ($\beta > 1$), and Agentic RL ($\beta = 1$) internalize perceptual grounding and deployment tolerances into Keye-Omni.
  \item \textbf{Feedback-driven next-round co-evolution:} Deployed checkpoints continuously generate new harness trajectories and reviewer-repaired hard negatives (\cref{sec:benchmark:formulation}), exposing shifted bottlenecks that drive both the next RSI cycle and subsequent RL curation.
\end{enumerate}

\begin{figure}[t]
  \centering
  \includegraphics[width=\linewidth]{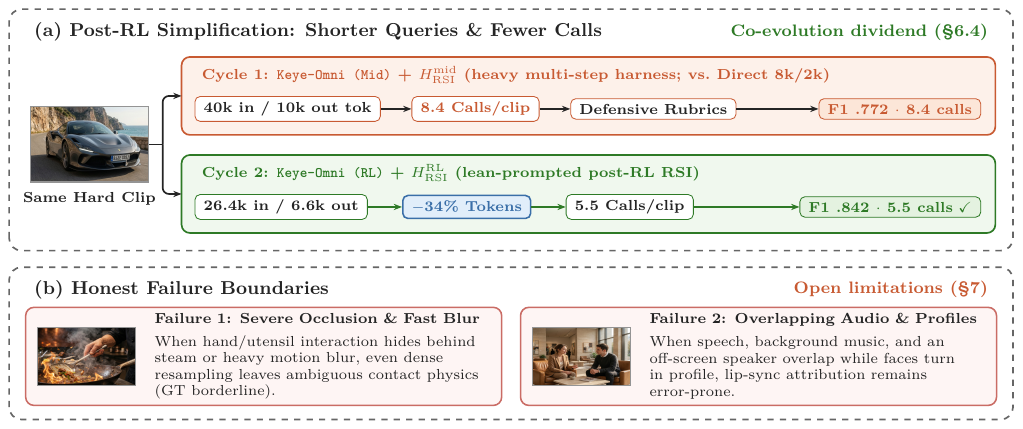}
  \caption{\textbf{Post-RL simplification and physical boundaries (\cref{sec:coevolution:loop,sec:conclusion}).} (a)~Re-running controlled RSI post-RL with lean-pipeline prompting cuts average token usage by 34\% (40k/10k $\to$ 26.4k/6.6k in/out) and prunes calls (8.4 $\to$ 5.5) while preserving F1 (.842; \cref{tab:simplification}). (b)~Two failure boundaries: severe occlusion with blur and overlapping off-screen speech.}
  \label{fig:demo-simplify}
\end{figure}

\paragraph{Post-RL harness simplification: leaner pipelines and lower token cost.}
Across alternating production cycles of harness RSI and verifiable RL, we observe an asymmetric complexity shift (\cref{tab:simplification}, \cref{fig:demo-simplify}a). On the 200-clip Motion Stability benchmark, the Mid-stage evolved harness ($H_{\mathrm{RSI}}^{\mathrm{mid}}$) averages 40k input and 10k output tokens per clip (50k total, versus 8k/2k for \texttt{direct}), while collapsing \texttt{Keye-Omni (Mid)} to \texttt{direct} drops F1 from .772 to .708. After \texttt{Keye-Omni (RL)} internalizes perceptual and decision boundaries (.842 F1 under $H_{\mathrm{RSI}}^{\mathrm{mid}}$), single-call \texttt{direct} improves by +3.5 points over Mid (.708 $\to$ .743) yet still trails the harness by nearly 10 points. Re-running controlled RSI with explicit lean-pipeline prompting ($H_{\mathrm{RSI}}^{\mathrm{RL}}$) cuts average token usage by roughly 34\% (26.4k input / 6.6k output tokens) and prunes calls from 8.4 to 5.5 while preserving the full .842 F1.

\begin{table*}[t]
\centering\small
\caption{\textbf{Controlled post-RL harness simplification on Motion Stability (\cref{sec:coevolution:loop}).} Comparison over the 200-clip Motion Stability benchmark across \texttt{Keye-Omni (Mid)} and \texttt{Keye-Omni (RL)} with the Mid-stage evolved harness ($H_{\mathrm{RSI}}^{\mathrm{mid}}$), single-call \texttt{direct}, and a lean-prompted post-RL RSI harness ($H_{\mathrm{RSI}}^{\mathrm{RL}}$) that cuts average token usage by 34\% (40k/10k $\to$ 26.4k/6.6k input/output tokens). Bold marks column-best values; green shading highlights the post-RL lean harness. Entries marked $^*$ anchor to \cref{tab:main} ($H^*$).}
\label{tab:simplification}
\setlength{\tabcolsep}{7.5pt}
\begingroup\setbox0=\hbox{%
\begin{tabular}{ll r r r}
\toprule
Backbone & Harness & Token Usage (In / Out) & Calls / Clip\down & F1\up \\
\midrule
\multicolumn{5}{l}{\textbf{(a) Pre-RL baseline (\texttt{Keye-Omni Mid})}} \\
\texttt{Keye-Omni (Mid)} & $H_{\mathrm{RSI}}^{\mathrm{mid}}$ (Cycle~1) & 40k / 10k & 8.4 & .772$^*$ \\
\texttt{Keye-Omni (Mid)} & \texttt{direct} & \textbf{8k / 2k} & \textbf{1.0} & .708 \\
\midrule
\multicolumn{5}{l}{\textbf{(b) Post-RL internalized (\texttt{Keye-Omni RL})}} \\
\texttt{Keye-Omni (RL)} & $H_{\mathrm{RSI}}^{\mathrm{mid}}$ (unchanged) & 40k / 10k & 8.4 & \textbf{.842}$^*$ \\
\texttt{Keye-Omni (RL)} & \texttt{direct} & \textbf{8k / 2k} & \textbf{1.0} & .743 \\
\rowcolor{rowhi}\textbf{\texttt{Keye-Omni (RL)}} & \textbf{$H_{\mathrm{RSI}}^{\mathrm{RL}}$ (lean-prompted)} & 26.4k / 6.6k ($-$34\%) & 5.5 & \textbf{.842} \\
\bottomrule
\end{tabular}%
}
\ifdim\wd0>\linewidth\resizebox{\linewidth}{!}{\usebox0}\else\usebox0\fi\endgroup
\end{table*}

\paragraph{Physical failure boundaries.}
Even after harness decomposition and RL alignment, two regimes remain physically difficult (\cref{fig:demo-simplify}b): (1)~severe occlusion and heavy motion blur where contact physics are obscured across frames (often borderline for human annotators as well), and (2)~overlapping speech, music, and off-screen speakers while faces turn into profile, where active-speaker and lip-sync attribution remain error-prone. These boundaries directly motivate the observed failure-mode catalog in \cref{tab:failure-modes}, the verified instrument inventory in \cref{tab:tools}, and the open directions in \cref{sec:conclusion}.
\FloatBarrier
\NeedspaceGuard{6\baselineskip}\section{Conclusion and Limitations}
\label{sec:conclusion}

We have presented \critic{}, a self-evolving evaluation harness that unifies omni-modal video generation evaluation and co-evolves with its underlying MLLM backbone. \critic{} factorizes monolithic judging into agentic context extraction and routing, global spatio-temporal recall over objective observations, tool-augmented verification with policy-decoupled adjudication, evidence collection, and optional video-level scoring. Separating general MLLM perception from overloaded contexts and shifting business rules lets one frozen backbone serve automated evaluation alongside PT/CT/QT data filtering via rubric swaps alone. Around four role-separated layers (\texttt{policy}, fast/slow \texttt{env}, \texttt{infra}, and \texttt{evolve}), dual-sandbox controlled recursive self-improvement (RSI) merges or splits partitions under first-failing-step attribution and variance gating while hardening verified \texttt{skill} heuristics into \texttt{policy}.

Without parameter updates, \critic{} consistently lifts every evaluated visual and audio criterion across both the Qwen family (\texttt{Qwen-3.8-Flash} for video, \texttt{Qwen-3.8-Omni-Flash} for audio) and \texttt{Gemini-4-Argon}, narrowing the visual cross-backbone gap while boosting both models strongly on audio (\cref{tab:training-free}). Even with weights frozen, controlled RSI delivers clear additional gains through first-failing-step attribution and disciplined asset revision (\cref{fig:protocol}c). Finally, combining mid-training harness trajectories with unified verifiable RL advances \texttt{Keye-Omni} past its mid-training baseline across both modalities (\cref{tab:main}), and lets subsequent RSI streamline pipelines and cut average token usage without sacrificing F1 (\cref{tab:simplification}).

These results clarify a clean division of labor for omni-modal video generation evaluation: \critic{} raises the effective observability ceiling of general MLLMs by restoring evidence obscured by downsampling, mixing, frame-rate limits, and attention dilution, while controlled RSI and verifiable RL internalize perceptual grounding and decision boundaries into model weights. Fixed, low-level, single-pass filters remain well served by standalone small models. Together, they form a scalable, auditable foundation for automated video evaluation and training-data curation.

\paragraph{Limitations: ceilings beyond harness engineering.}
Four structural boundaries remain beyond what orchestration and prompting alone can break:
\begin{enumerate}\setlength{\itemsep}{2pt}
  \item \textbf{Base perception, physics, and reasoning.} When failures stem from missing base knowledge instead of poor observability (such as rare glyphs, unseen physical sounds like billiard-ball impacts, violations of mechanics or optics, or complex logical instructions), neither tools nor longer rubrics recover accuracy. These limitations reflect base MLLM physics perception and world knowledge.
  \item \textbf{Tool domain shift and over-reliance.} External instruments degrade sharply outside their canonical domains, such as \texttt{InsightFace} on profiles or anime, \texttt{OCR} on stylized text, \texttt{TransNetV2} on flash transitions, and \texttt{HTDemucs} under heavy reverb. Blindly trusting erroneous tool outputs creates subtle systemic errors; in practice, MLLM cross-verification of tool evidence (such as reviewing \texttt{TransNetV2} cut candidates) is necessary to keep false alarms low.
  \item \textbf{Open-world unknowns, spatial continuity, and global taste.} Rubrics, \texttt{skill} SOPs, and tools lag behind novel artifacts produced by newer generators. Local crops and short temporal windows do not supply global spatial and lighting memory across cuts, and orthogonal decomposition trades off global cinematic taste against crisp rule-level checks.
  \item \textbf{Label-noise ceilings, RSI selection optimism, and scaffolding dependence.} Borderline defects are bounded by human annotator disagreement, beyond which chasing marginal gains risks overfitting annotator preference; similarly, repeated RSI rounds on a single development split require fresh held-out verification to guard against selection optimism. Likewise, frozen backbones rely on long defensive rules and multimodal few-shots to hold decision boundaries, whereas scaffolding-free performance requires RL weight internalization.
\end{enumerate}

\paragraph{Future work: zero-shot agentic reward models for video diffusion.}
We have not yet integrated \critic{} into online post-training of video generation models, yet the path is increasingly practical. Because the RL stage itself concentrates on a small subset of hard, high-quality tasks, the inference latency and cost of running an MLLM paired with a harness are far from prohibitive, analogous to the agentic reward models used when training LLMs for coding. Moreover, recent work in image generation already shows that pretrained MLLMs can serve directly as zero-shot reward models, exemplified by SpectraReward~\citep{huang2026readitback}; as MLLM understanding continues to advance, this paradigm will draw growing attention. Integrating a zero-shot MLLM as an agentic reward model into video diffusion post-training is therefore our immediate next step.
\NeedspaceGuard{5\baselineskip}\phantomsection
\addcontentsline{toc}{section}{Contributors}
\section*{Contributors\enspace{\normalsize\mdseries\color{black!65}(Alphabetical order)}}\label{sec:contributors}

\begingroup
\setlength{\parskip}{1.5pt}
\def\AuthSep{,\hskip 0.38em plus 0.08em minus 0.04em\relax}%
\raggedright

\vspace{0.02em}
\noindent{\sffamily\bfseries\normalsize Core Contributors}\par\nopagebreak[4]\vspace{1pt}
\noindent Kai~Cheng\par

\vspace{0.12em}
\noindent{\sffamily\bfseries\normalsize Project Leaders}\par\nopagebreak[4]\vspace{1pt}
\noindent Hongyi~Fu\AuthSep Bin~Wen\par

\vspace{0.12em}
\noindent{\sffamily\bfseries\normalsize Contributors}\par\nopagebreak[4]\vspace{1pt}
\noindent Haonan~Fan\AuthSep Changyi~Liu\AuthSep Zeyu~Wang\AuthSep Xuanyu~Zheng\par

\vspace{0.12em}
\noindent{\sffamily\bfseries\normalsize Project Sponsors}\par\nopagebreak[4]\vspace{1pt}
\noindent Tingting~Gao\par
\endgroup

\clearpage
\phantomsection
\addcontentsline{toc}{section}{References}
\bibliographystyle{kling/plainnat}
\bibliography{paper}

@article{uhlich2023cdx23,
  title = {{The Sound Demixing Challenge 2023 -- Cinematic Demixing Track}},
  author = {Stefan Uhlich and Giorgio Fabbro and Masato Hirano and Shusuke Takahashi and Gordon Wichern and Jonathan Le Roux and Dipam Chakraborty and Sharada Mohanty and Kai Li and Yi Luo and Jianwei Yu and Rongzhi Gu and Roman Solovyev and Alexander Stempkovskiy and Tatiana Habruseva and Mikhail Sukhovei and Yuki Mitsufuji},
  journal = {arXiv preprint arXiv:2308.06981},
  year = {2023},
  eprint = {2308.06981},
  archivePrefix = {arXiv},
  primaryClass = {eess.AS},
  url = {https://arxiv.org/abs/2308.06981}
}

@article{long2026videonexus,
  title = {{VideoNexus: Video Perception Beyond the Reasoning Context}},
  author = {Yancheng Long and Xuanyu Zheng and Wei Chen and Luoyuan Zhang and Haoyang Xu and Bin Wen and Tingting Gao},
  journal = {arXiv preprint arXiv:2611.21392},
  year = {2026},
  eprint = {2611.21392},
  archivePrefix = {arXiv},
  primaryClass = {cs.CV},
  url = {https://arxiv.org/abs/2611.21392}
}

@article{zheng2026vibevideoagent,
  title = {{VibeVideoAgent: Closing the Perceptual Loop for Code-Driven Video Generation}},
  author = {Xuanyu Zheng and Luoyuan Zhang and Yancheng Long and Haoyang Xu and Muxi Diao and Yuzhe Chen and Kaiyu Jiang and Bin Wen and Tingting Gao},
  journal = {arXiv preprint arXiv:2611.34237},
  year = {2026},
  eprint = {2611.34237},
  archivePrefix = {arXiv},
  primaryClass = {cs.CV},
  url = {https://arxiv.org/abs/2611.34237}
}

@article{he2025videoscore2,
  title = {{VideoScore2: Think before You Score in Generative Video Evaluation}},
  author = {He, Xuan and Dongfu Jiang and Nie, Ping and Minghao Liu and Jiang, Zhengxuan and Su, Mingyi and Wentao Ma and Lin, Junru and Chun Jhen Ye and Lu, Yi and Wu, Keming and Schneider, Benjamin and Quy Duc Do and Zhuofeng Li and Jia, Yiming and Yu-Xuan Zhang and Cheng, Guo and Haozhe Wang and Wangchunshu Zhou and Lin, Qunshu and Yuanxing Zhang and Ge Zhang and Wenhao Huang and Chen, Wenhu},
  journal = {arXiv preprint arXiv:2509.22799},
  year = {2025},
  eprint = {2509.22799},
  archivePrefix = {arXiv},
  primaryClass = {cs.CV},
  url = {https://arxiv.org/abs/2509.22799}
}

@article{liu2025improving,
  title = {{Improving Video Generation with Human Feedback}},
  author = {Jie Liu and Gongye Liu and Jiajun Liang and others},
  journal = {arXiv preprint arXiv:2501.13918},
  year = {2025},
  eprint = {2501.13918},
  archivePrefix = {arXiv},
  primaryClass = {cs.CV},
  url = {https://arxiv.org/abs/2501.13918}
}

@article{xu2024visionreward,
  title = {{VisionReward: Fine-Grained Multi-Dimensional Human Preference Learning for Image and Video Generation}},
  author = {Jiazheng Xu and Yu Huang and Jiale Cheng and others},
  journal = {arXiv preprint arXiv:2412.21059},
  year = {2024},
  eprint = {2412.21059},
  archivePrefix = {arXiv},
  primaryClass = {cs.CV},
  url = {https://arxiv.org/abs/2412.21059}
}

@article{wang2025unified,
  title = {{Unified Reward Model for Multimodal Understanding and Generation}},
  author = {Yibin Wang and Yuhang Zang and Hao Li and Cheng Jin and Jiaqi Wang},
  journal = {arXiv preprint arXiv:2503.05236},
  year = {2025},
  eprint = {2503.05236},
  archivePrefix = {arXiv},
  primaryClass = {cs.CV},
  url = {https://arxiv.org/abs/2503.05236}
}

@article{long2025vista,
  title = {{VISTA: A Test-Time Self-Improving Video Generation Agent}},
  author = {Do Xuan Long and Xingchen Wan and Hootan Nakhost and Chen-Yu Lee and Tomas Pfister and Sercan Ö. Arık},
  journal = {arXiv preprint arXiv:2510.15831},
  year = {2025},
  eprint = {2510.15831},
  archivePrefix = {arXiv},
  primaryClass = {cs.CV},
  url = {https://arxiv.org/abs/2510.15831}
}

@article{yang2025videogeneval,
  title = {{VideoGen-Eval: Agent-based System for Video Generation Evaluation}},
  author = {Yuhang Yang and Ke Fan and Shangkun Sun and Hongxiang Li and Ailing Zeng and Feilin Han and Wei Zhai and Wei Liu and Cao, Yang and Zheng-Jun Zha},
  journal = {arXiv preprint arXiv:2503.23452},
  year = {2025},
  eprint = {2503.23452},
  archivePrefix = {arXiv},
  primaryClass = {cs.CV},
  url = {https://arxiv.org/abs/2503.23452}
}

@article{song2026vqqa,
  title = {{VQQA: An Agentic Approach for Video Evaluation and Quality Improvement}},
  author = {Yiwen Song and Tomas Pfister and Yale Song},
  journal = {arXiv preprint arXiv:2603.12310},
  year = {2026},
  eprint = {2603.12310},
  archivePrefix = {arXiv},
  primaryClass = {cs.CV},
  url = {https://arxiv.org/abs/2603.12310}
}

@article{you2026agentasajudge,
  title = {{Agent-as-a-Judge}},
  author = {Runyang You and Hongru Cai and Caiqi Zhang and Qiancheng Xu and Meng Liu and Tiezheng Yu and Yongqi Li and Wenjie Li},
  journal = {arXiv preprint arXiv:2601.05111},
  year = {2026},
  eprint = {2601.05111},
  archivePrefix = {arXiv},
  primaryClass = {cs.CL},
  url = {https://arxiv.org/abs/2601.05111}
}

@article{xu2025incentivizing,
  title = {{Incentivizing Agentic Reasoning in LLM Judges via Tool-Integrated Reinforcement Learning}},
  author = {Xu, Ran and Chen, Jingjing and Ye, Jiayu and Wu, Yu and Yan, Jun and Yang, Carl and Yu, Hongkun},
  journal = {arXiv preprint arXiv:2510.23038},
  year = {2025},
  eprint = {2510.23038},
  archivePrefix = {arXiv},
  primaryClass = {cs.CL},
  url = {https://arxiv.org/abs/2510.23038}
}

@article{he2024videoscore,
  title = {{VideoScore: Building Automatic Metrics to Simulate Fine-grained Human Feedback for Video Generation}},
  author = {Xuan He and Dongfu Jiang and Ge Zhang and others},
  journal = {arXiv preprint arXiv:2406.15252},
  year = {2024},
  eprint = {2406.15252},
  archivePrefix = {arXiv},
  primaryClass = {cs.CV},
  url = {https://arxiv.org/abs/2406.15252}
}

@article{zhang2025videorewardbench,
  title = {{VideoRewardBench: Comprehensive Evaluation of Multimodal Reward Models for Video Understanding}},
  author = {Zhihong Zhang and Xiaojian Huang and Jin Xu and Zhuodong Luo and Xinzhi Wang and Jiansheng Wei and Xuejin Chen},
  journal = {arXiv preprint arXiv:2509.00484},
  year = {2025},
  eprint = {2509.00484},
  archivePrefix = {arXiv},
  primaryClass = {cs.CV},
  url = {https://arxiv.org/abs/2509.00484}
}

@article{zhang2026firmvideo,
  title = {{FIRM-Video: Check Before You Score for Reliable Text-to-Video Reward Modeling}},
  author = {Zhang, Peiyuan and Xiangyu Zhao and Hongbo Liu and Xiaoxing Hu and Mingxin Liu and Shuran Ma and Yunhang Shen and Jian Hu and Haihan Gao and Haoyu Cao and Xue Yang},
  journal = {arXiv preprint arXiv:2608.21839},
  year = {2026},
  eprint = {2608.21839},
  archivePrefix = {arXiv},
  primaryClass = {cs.CV},
  url = {https://arxiv.org/abs/2608.21839}
}

@article{tang2026artifactbench,
  title = {{Artifact-Bench: Evaluating MLLMs on Detecting and Assessing the Artifacts of AI-Generated Videos}},
  author = {Yuqi Tang and Yang Shi and Zhuoran Zhang and Qixun Wang and Xuehai Bai and Yue Ding and Ruizhe Chen and Bohan Zeng and Xinlong Chen and Xuanyu Zhu and Bozhou Li and Yuran Wang and Yifan Dai and Chengzhuo Tong and Xinyu Liu and Yiyan Ji and Yujie Wei and Yuhao Dong and Shilin Yan and Fengxiang Wang and Yi-Fan Zhang and Haotian Wang and Yuanxing Zhang and Pengfei Wan},
  journal = {arXiv preprint arXiv:2605.18984},
  year = {2026},
  eprint = {2605.18984},
  archivePrefix = {arXiv},
  primaryClass = {cs.CV},
  url = {https://arxiv.org/abs/2605.18984}
}

@article{zeng2026videoargus,
  title = {{VideoArgus: Agentic Rubric-Grounded Unified Evaluation for Video Generation and Editing}},
  author = {Ziyun Zeng and Zixuan Wang and Yongsheng Yu and Hang Hua and Jiebo Luo},
  journal = {arXiv preprint arXiv:2608.05485},
  year = {2026},
  eprint = {2608.05485},
  archivePrefix = {arXiv},
  primaryClass = {cs.CV},
  url = {https://arxiv.org/abs/2608.05485}
}

@article{li2025skyra,
  title = {{Skyra: AI-Generated Video Detection via Grounded Artifact Reasoning}},
  author = {Yifei Li and Wenzhao Zheng and Yanran Zhang and others},
  journal = {arXiv preprint arXiv:2512.15693},
  year = {2025},
  eprint = {2512.15693},
  archivePrefix = {arXiv},
  primaryClass = {cs.CV},
  url = {https://arxiv.org/abs/2512.15693}
}

@article{hu2025benchmarking,
  title = {{Benchmarking Scientific Understanding and Reasoning for Video Generation using VideoScience-Bench}},
  author = {Lanxiang Hu and Abhilash Shankarampeta and Yixin Huang and others},
  journal = {arXiv preprint arXiv:2512.02942},
  year = {2025},
  eprint = {2512.02942},
  archivePrefix = {arXiv},
  primaryClass = {cs.CV},
  url = {https://arxiv.org/abs/2512.02942}
}

@article{zou2025unlocking,
  title = {{Unlocking Vision-Language Models for Video Anomaly Detection via Fine-Grained Prompting}},
  author = {Shu Zou and Xinyu Tian and Lukas Wesemann and Fabian Waschkowski and Zhaoyuan Yang and Jing Zhang},
  journal = {arXiv preprint arXiv:2510.02155},
  year = {2025},
  eprint = {2510.02155},
  archivePrefix = {arXiv},
  primaryClass = {cs.CV},
  url = {https://arxiv.org/abs/2510.02155}
}

@article{wang2026cac,
  title = {{CaC: Advancing Video Reward Models via Hierarchical Spatiotemporal Concentrating}},
  author = {Jiyuan Wang and Huan Ouyang and Jiuzhou Lin and Chunyu Lin and Dewen Fan and Boheng Zhang and Haonan Fan and Honglie Wang and Yiyang Fan and Zhenlong Yuan and Yongrui Heng and Guosheng Lin and Fan Yang},
  journal = {arXiv preprint arXiv:2605.11723},
  year = {2026},
  eprint = {2605.11723},
  archivePrefix = {arXiv},
  primaryClass = {cs.CV},
  url = {https://arxiv.org/abs/2605.11723}
}

@article{huang2023vbench,
  title = {{VBench: Comprehensive Benchmark Suite for Video Generative Models}},
  author = {Ziqi Huang and Yinan He and Jiashuo Yu and others},
  journal = {arXiv preprint arXiv:2311.17982},
  year = {2023},
  eprint = {2311.17982},
  archivePrefix = {arXiv},
  primaryClass = {cs.CV},
  url = {https://arxiv.org/abs/2311.17982}
}

@article{liu2023evalcrafter,
  title = {{EvalCrafter: Benchmarking and Evaluating Large Video Generation Models}},
  author = {Yaofang Liu and Xiaodong Cun and Xuebo Liu and others},
  journal = {arXiv preprint arXiv:2310.11440},
  year = {2023},
  eprint = {2310.11440},
  archivePrefix = {arXiv},
  primaryClass = {cs.CV},
  url = {https://arxiv.org/abs/2310.11440}
}

@article{kou2024subjectivealigned,
  title = {{Subjective-Aligned Dataset and Metric for Text-to-Video Quality Assessment}},
  author = {Tengchuan Kou and Xiaohong Liu and Zicheng Zhang and others},
  journal = {arXiv preprint arXiv:2403.11956},
  year = {2024},
  eprint = {2403.11956},
  archivePrefix = {arXiv},
  primaryClass = {cs.CV},
  url = {https://arxiv.org/abs/2403.11956}
}

@article{chen2024gaia,
  title = {{GAIA: Rethinking Action Quality Assessment for AI-Generated Videos}},
  author = {Zijian Chen and Wei Sun and Yuan Tian and others},
  journal = {arXiv preprint arXiv:2406.06087},
  year = {2024},
  eprint = {2406.06087},
  archivePrefix = {arXiv},
  primaryClass = {cs.CV},
  url = {https://arxiv.org/abs/2406.06087}
}

@article{liang2023rich,
  title = {{Rich Human Feedback for Text-to-Image Generation}},
  author = {Youwei Liang and Junfeng He and Gang Li and others},
  journal = {arXiv preprint arXiv:2312.10240},
  year = {2023},
  eprint = {2312.10240},
  archivePrefix = {arXiv},
  primaryClass = {cs.CV},
  url = {https://arxiv.org/abs/2312.10240}
}

@article{wu2022exploring,
  title = {{Exploring Video Quality Assessment on User Generated Contents from Aesthetic and Technical Perspectives}},
  author = {Haoning Wu and Erli Zhang and Liang Liao and others},
  journal = {arXiv preprint arXiv:2211.04894},
  year = {2022},
  eprint = {2211.04894},
  archivePrefix = {arXiv},
  primaryClass = {cs.CV},
  url = {https://arxiv.org/abs/2211.04894}
}

@article{chandra2025deepfakeeval2024,
  title = {{Deepfake-Eval-2024: A Multi-Modal In-the-Wild Benchmark of Deepfakes Circulated in 2024}},
  author = {Chandra, Nuria Alina and Lee, Hannah and Ryan Murtfeldt and Qiu, Lin and Karmakar, Arnab and Emmanuel Tanumihardja and Kevin Farhat and Ben Caffee and Changyeon Lee and Jongwook Choi and Sejin Paik and Aerin Kim and Oren Etzioni},
  journal = {arXiv preprint arXiv:2503.02857},
  year = {2025},
  eprint = {2503.02857},
  archivePrefix = {arXiv},
  primaryClass = {cs.CV},
  url = {https://arxiv.org/abs/2503.02857}
}

@article{bucher2024finetuned,
  title = {{Fine-Tuned 'Small' LLMs (Still) Significantly Outperform Zero-Shot Generative AI Models in Text Classification}},
  author = {Martin Juan José Bucher and Marco Martini},
  journal = {arXiv preprint arXiv:2406.08660},
  year = {2024},
  eprint = {2406.08660},
  archivePrefix = {arXiv},
  primaryClass = {cs.CL},
  url = {https://arxiv.org/abs/2406.08660}
}

@article{pecher2024comparing,
  title = {{Comparing Specialised Small and General Large Language Models on Text Classification: 100 Labelled Samples to Achieve Break-Even Performance}},
  author = {Branislav Pecher and Ivan Srba and Maria Bielikova},
  journal = {arXiv preprint arXiv:2402.12819},
  year = {2024},
  eprint = {2402.12819},
  archivePrefix = {arXiv},
  primaryClass = {cs.CL},
  url = {https://arxiv.org/abs/2402.12819}
}

@article{liu2025uve,
  title = {{UVE: Are MLLMs Unified Evaluators for AI-Generated Videos?}},
  author = {Yuanxin Liu and Rui Zhu and Shuhuai Ren and others},
  journal = {arXiv preprint arXiv:2503.09949},
  year = {2025},
  eprint = {2503.09949},
  archivePrefix = {arXiv},
  primaryClass = {cs.CV},
  url = {https://arxiv.org/abs/2503.09949}
}

@article{comanici2025gemini,
  title = {{Gemini 2.5: Pushing the Frontier with Advanced Reasoning, Multimodality, Long Context, and Next Generation Agentic Capabilities}},
  author = {Gheorghe Comanici and Eric Bieber and Mike Schaekermann and others},
  journal = {arXiv preprint arXiv:2507.06261},
  year = {2025},
  eprint = {2507.06261},
  archivePrefix = {arXiv},
  primaryClass = {cs.CL},
  url = {https://arxiv.org/abs/2507.06261}
}

@article{liu2025videoreasonbench,
  title = {{VideoReasonBench: Can MLLMs Perform Vision-Centric Complex Video Reasoning?}},
  author = {Yuanxin Liu and Kun Ouyang and Haoning Wu and Yi Liu and Lin Sui and Xinhao Li and Yan Zhong and Yann Philippe Charles and Xinyu Zhou and Xu Sun},
  journal = {arXiv preprint arXiv:2505.23359},
  year = {2025},
  eprint = {2505.23359},
  archivePrefix = {arXiv},
  primaryClass = {cs.CV},
  url = {https://arxiv.org/abs/2505.23359}
}

@article{lin2025seeing,
  title = {{Seeing Before Reasoning: A Unified Framework for Generalizable and Explainable Fake Image Detection}},
  author = {Kaiqing Lin and Zhiyuan Yan and Ruoxin Chen and others},
  journal = {arXiv preprint arXiv:2509.25502},
  year = {2025},
  eprint = {2509.25502},
  archivePrefix = {arXiv},
  primaryClass = {cs.CV},
  url = {https://arxiv.org/abs/2509.25502}
}

@article{tong2024eyes,
  title = {{Eyes Wide Shut? Exploring the Visual Shortcomings of Multimodal LLMs}},
  author = {Shengbang Tong and Zhuang Liu and Yuexiang Zhai and Yi Ma and Yann LeCun and Saining Xie},
  journal = {arXiv preprint arXiv:2401.06209},
  year = {2024},
  eprint = {2401.06209},
  archivePrefix = {arXiv},
  primaryClass = {cs.CV},
  url = {https://arxiv.org/abs/2401.06209}
}

@article{jaroslawicz2025how,
  title = {{How Many Instructions Can LLMs Follow at Once?}},
  author = {Daniel Jaroslawicz and Brendan Whiting and Parth Shah and Karime Maamari},
  journal = {arXiv preprint arXiv:2507.11538},
  year = {2025},
  eprint = {2507.11538},
  archivePrefix = {arXiv},
  primaryClass = {cs.AI},
  url = {https://arxiv.org/abs/2507.11538}
}

@article{martin2026classifier,
  title = {{Classifier Context Rot: Monitor Performance Degrades with Context Length}},
  author = {Sam Martin and Fabien Roger},
  journal = {arXiv preprint arXiv:2605.12366},
  year = {2026},
  eprint = {2605.12366},
  archivePrefix = {arXiv},
  primaryClass = {cs.AI},
  url = {https://arxiv.org/abs/2605.12366}
}

@article{liu2026length,
  title = {{Length Is Cheap, Competition Is Not: Attention Predicts Context Rot in Retrieval}},
  author = {Yinuo Liu},
  journal = {arXiv preprint arXiv:2611.04169},
  year = {2026},
  eprint = {2611.04169},
  archivePrefix = {arXiv},
  primaryClass = {cs.CL},
  url = {https://arxiv.org/abs/2611.04169}
}

@article{khattab2023dspy,
  title = {{DSPy: Compiling Declarative Language Model Calls into Self-Improving Pipelines}},
  author = {Omar Khattab and Arnav Singhvi and Paridhi Maheshwari and Zhiyuan Zhang and Keshav Santhanam and Sri Vardhamanan and Saiful Haq and Sharma, Ashutosh and Thomas T. Joshi and Hanna Moazam and Heather Miller and Matei Zaharia and Christopher Potts},
  journal = {arXiv preprint arXiv:2310.03714},
  year = {2023},
  eprint = {2310.03714},
  archivePrefix = {arXiv},
  primaryClass = {cs.CL},
  url = {https://arxiv.org/abs/2310.03714}
}

@article{agrawal2025gepa,
  title = {{GEPA: Reflective Prompt Evolution Can Outperform Reinforcement Learning}},
  author = {Lakshya A Agrawal and Tan, Shangyin and Dilara Soylu and Noah Ziems and Rishi Khare and Krista Opsahl-Ong and Arnav Singhvi and Herumb Shandilya and Michael J. Ryan and Meng Jiang and Christopher Potts and Koushik Sen and Alexandros G. Dimakis and Ion Gabriel Stoica and Dan Klein and Matei Zaharia and Omar Khattab},
  journal = {arXiv preprint arXiv:2507.19457},
  year = {2025},
  eprint = {2507.19457},
  archivePrefix = {arXiv},
  primaryClass = {cs.CL},
  url = {https://arxiv.org/abs/2507.19457}
}

@article{zhang2024aflow,
  title = {{AFlow: Automating Agentic Workflow Generation}},
  author = {Jiayi Zhang and Jinyu Xiang and Zhaoyang Yu and Fengwei Teng and Xionghui Chen and Jiaqi Chen and Mingchen Zhuge and Xin Cheng and Sirui Hong and Jinlin Wang and Zheng, Bingnan and Bang Liu and Yuyu Luo and Chenglin Wu},
  journal = {arXiv preprint arXiv:2410.10762},
  year = {2024},
  eprint = {2410.10762},
  archivePrefix = {arXiv},
  primaryClass = {cs.AI},
  url = {https://arxiv.org/abs/2410.10762}
}

@article{lin2026videoharnesssrsi,
  title = {{VideoHarness-SRSI: Structured Recursive Self-Improvement for Video Understanding Harness}},
  author = {Zihao Lin and Haoyu Dong and Haobo Xu and Chi-Chih Chang and Xuying Ning and Yinglong Xia and Shuang Yang and Zhuokai Zhao and Xinying Song and Dongfang Liu and Lifu Huang and Yang Song and Qifan Wang},
  journal = {arXiv preprint arXiv:2610.19424},
  year = {2026},
  eprint = {2610.19424},
  archivePrefix = {arXiv},
  primaryClass = {cs.CV},
  url = {https://arxiv.org/abs/2610.19424}
}

@article{blum2015ladder,
  title = {{The Ladder: A Reliable Leaderboard for Machine Learning Competitions}},
  author = {Avrim Blum and Moritz Hardt},
  journal = {arXiv preprint arXiv:1502.04585},
  year = {2015},
  eprint = {1502.04585},
  archivePrefix = {arXiv},
  primaryClass = {cs.LG},
  url = {https://arxiv.org/abs/1502.04585}
}

@article{wang2026thinking,
  title = {{Thinking with Frames: Generative Video Distortion Evaluation via Frame Reward Model}},
  author = {Yuan Wang and Borui Liao and Huijuan Huang and others},
  journal = {arXiv preprint arXiv:2601.04033},
  year = {2026},
  eprint = {2601.04033},
  archivePrefix = {arXiv},
  primaryClass = {cs.CV},
  url = {https://arxiv.org/abs/2601.04033}
}

@article{song2025vfeval,
  title = {{VF-Eval: Evaluating Multimodal LLMs for Generating Feedback on AIGC Videos}},
  author = {Tingyu Song and Tongyan Hu and Guo Gan and Yilun Zhao},
  journal = {arXiv preprint arXiv:2505.23693},
  year = {2025},
  eprint = {2505.23693},
  archivePrefix = {arXiv},
  primaryClass = {cs.CV},
  url = {https://arxiv.org/abs/2505.23693}
}

@article{chinchure2025spotlight,
  title = {{Spotlight: Identifying and Localizing Video Generation Errors Using VLMs}},
  author = {Aditya Chinchure and Sahithya Ravi and Pushkar Shukla and Vered Shwartz and Leonid Sigal},
  journal = {arXiv preprint arXiv:2511.18102},
  year = {2025},
  eprint = {2511.18102},
  archivePrefix = {arXiv},
  primaryClass = {cs.CV},
  url = {https://arxiv.org/abs/2511.18102}
}

@article{zhang2026physioneval,
  title = {{Physion-Eval: Evaluating Physical Realism in Generated Video via Human Reasoning}},
  author = {Qin Zhang and Peiyu Jing and Hong-Xing Yu and Fangqiang Ding and Fan Nie and Weimin Wang and Yilun Du and James Y. Zou and Jiajun Wu and Bing Shuai},
  journal = {arXiv preprint arXiv:2603.19607},
  year = {2026},
  eprint = {2603.19607},
  archivePrefix = {arXiv},
  primaryClass = {cs.CV},
  url = {https://arxiv.org/abs/2603.19607}
}

@article{fu2025learning,
  title = {{Learning Human-Perceived Fakeness in AI-Generated Videos via Multimodal LLMs}},
  author = {Xingyu Fu and Siyi Liu and Yinuo Xu and others},
  journal = {arXiv preprint arXiv:2509.22646},
  year = {2025},
  eprint = {2509.22646},
  archivePrefix = {arXiv},
  primaryClass = {cs.CV},
  url = {https://arxiv.org/abs/2509.22646}
}

@article{wu2025qsave,
  title = {{Q-Save: Towards Scoring and Attribution for Generated Video Evaluation}},
  author = {Xiele Wu and Mingtao Chen and Zicheng Zhang and Yixian Liu and Yiming Liu and Jianxiang Lu and Jin Wang and Shushi Wang and Chunyi Li and Zhichao Hu and Yuhong Liu and Xiongkuo Min and Guangtao Zhai and Xiaohong Liu},
  journal = {arXiv preprint arXiv:2511.18825},
  year = {2025},
  eprint = {2511.18825},
  archivePrefix = {arXiv},
  primaryClass = {cs.CV},
  url = {https://arxiv.org/abs/2511.18825}
}

@article{lian2025solireward,
  title = {{SoliReward: Mitigating Susceptibility to Reward Hacking and Annotation Noise in Video Generation Reward Models}},
  author = {Jiesong Lian and Ruizhe Zhong and Zixiang Zhou and others},
  journal = {arXiv preprint arXiv:2512.22170},
  year = {2025},
  eprint = {2512.22170},
  archivePrefix = {arXiv},
  primaryClass = {cs.LG},
  url = {https://arxiv.org/abs/2512.22170}
}

@article{li2025worldmodelbench,
  title = {{WorldModelBench: Judging Video Generation Models As World Models}},
  author = {Dacheng Li and Yunhao Fang and Yukang Chen and others},
  journal = {arXiv preprint arXiv:2502.20694},
  year = {2025},
  eprint = {2502.20694},
  archivePrefix = {arXiv},
  primaryClass = {cs.CV},
  url = {https://arxiv.org/abs/2502.20694}
}

@article{bansal2025videophy2,
  title = {{VideoPhy-2: A Challenging Action-Centric Physical Commonsense Evaluation in Video Generation}},
  author = {Hritik Bansal and Clark Peng and Yonatan Bitton and Roman Goldenberg and Aditya Grover and Kai-Wei Chang},
  journal = {arXiv preprint arXiv:2503.06800},
  year = {2025},
  eprint = {2503.06800},
  archivePrefix = {arXiv},
  primaryClass = {cs.CV},
  url = {https://arxiv.org/abs/2503.06800}
}

@article{zhang2025qeval100k,
  title = {{Q-Eval-100K: Evaluating Visual Quality and Alignment Level for Text-to-Vision Content}},
  author = {Zicheng Zhang and Tengchuan Kou and Shushi Wang and others},
  journal = {arXiv preprint arXiv:2503.02357},
  year = {2025},
  eprint = {2503.02357},
  archivePrefix = {arXiv},
  primaryClass = {cs.CV},
  url = {https://arxiv.org/abs/2503.02357}
}

@article{zhang2026verusinsight,
  title = {{Verus-Insight: Towards Explainable Artifact Detection in AI-Generated Videos}},
  author = {Zhuoran Zhang and Yang Shi and Qixun Wang and Tengfei Liu and Yuqi Tang and Xuanyu Zhu and Yizhuo Jia and Jingyun Hua and Shixuan Liu and Xianghua Ying and Haotian Wang and Yuanxing Zhang and Pengfei Wan and Wenjing Yang},
  journal = {arXiv preprint arXiv:2610.30866},
  year = {2026},
  eprint = {2610.30866},
  archivePrefix = {arXiv},
  primaryClass = {cs.CV},
  url = {https://arxiv.org/abs/2610.30866}
}

@article{deepseekai2025deepseekr1,
  title = {{DeepSeek-R1: Incentivizing Reasoning Capability in LLMs via Reinforcement Learning}},
  author = {DeepSeek-AI and Daya Guo and Dejian Yang and others},
  journal = {arXiv preprint arXiv:2501.12948},
  year = {2025},
  eprint = {2501.12948},
  archivePrefix = {arXiv},
  primaryClass = {cs.CL},
  url = {https://arxiv.org/abs/2501.12948}
}

@article{shao2024deepseekmath,
  title = {{DeepSeekMath: Pushing the Limits of Mathematical Reasoning in Open Language Models}},
  author = {Zhihong Shao and Peiyi Wang and Qihao Zhu and Xu, Runxin and Junxiao Song and Xiao Bi and Haowei Zhang and Mingchuan Zhang and Y. K. Li and Yingjun Wu and Daya Guo},
  journal = {arXiv preprint arXiv:2402.03300},
  year = {2024},
  eprint = {2402.03300},
  archivePrefix = {arXiv},
  primaryClass = {cs.CL},
  url = {https://arxiv.org/abs/2402.03300}
}

@article{huang2026readitback,
  title = {{Read It Back: Pretrained MLLMs Are Zero-Shot Reward Models for Text-to-Image Generation}},
  author = {Runhui Huang and Qihui Zhang and Zhe Liu and Yu Gao and Jie Wu and Hengshuang Zhao},
  journal = {arXiv preprint arXiv:2607.11886},
  year = {2026},
  eprint = {2607.11886},
  archivePrefix = {arXiv},
  primaryClass = {cs.CV},
  url = {https://arxiv.org/abs/2607.11886}
}

@article{soucek2024transnetv2,
  title = {{TransNet V2: An Effective Deep Network Architecture for Fast Shot Transition Detection}},
  author = {Tom{\'a}{\v{s}} Sou{\v{c}}ek and Jakub Loko{\v{c}}},
  journal = {arXiv preprint arXiv:2008.04838},
  year = {2020},
  eprint = {2008.04838},
  archivePrefix = {arXiv},
  primaryClass = {cs.CV},
  url = {https://arxiv.org/abs/2008.04838}
}

@inproceedings{rouard2023htdemucs,
  title = {{Hybrid Transformers for Music Source Separation}},
  author = {Simon Rouard and Francisco Massa and Alexandre D{\'e}fossez},
  booktitle = {IEEE International Conference on Acoustics, Speech and Signal Processing (ICASSP)},
  year = {2023},
  eprint = {2211.08553},
  archivePrefix = {arXiv},
  primaryClass = {cs.SD},
  url = {https://arxiv.org/abs/2211.08553}
}

@inproceedings{deng2019arcface,
  title = {{ArcFace: Additive Angular Margin Loss for Deep Face Recognition}},
  author = {Jiankang Deng and Jia Guo and Niannan Xue and Stefanos Zafeiriou},
  booktitle = {Proceedings of the IEEE/CVF Conference on Computer Vision and Pattern Recognition (CVPR)},
  year = {2019},
  eprint = {1801.07698},
  archivePrefix = {arXiv},
  primaryClass = {cs.CV},
  url = {https://arxiv.org/abs/1801.07698}
}

@inproceedings{chung2016syncnet,
  title = {{Out of Time: Automated Lip Sync in the Wild}},
  author = {Joon Son Chung and Andrew Zisserman},
  booktitle = {Asian Conference on Computer Vision (ACCV) Workshops},
  year = {2016}
}

@inproceedings{tao2021talknet,
  title = {{Is Someone Speaking? Exploring Long-Term Temporal Features for Audio-Visual Active Speaker Detection}},
  author = {Ruijie Tao and Zexu Pan and Rohan Kumar Das and Xinyuan Qian and Mike Zheng Shou and Haizhou Li},
  booktitle = {Proceedings of the 29th ACM International Conference on Multimedia (ACM MM)},
  year = {2021},
  eprint = {2107.06592},
  archivePrefix = {arXiv},
  primaryClass = {cs.CV},
  url = {https://arxiv.org/abs/2107.06592}
}

@misc{silero2021vad,
  title = {{Silero VAD: Pre-Trained Enterprise-Grade Voice Activity Detector (VAD), Number Detector and Language Classifier}},
  author = {{Silero Team}},
  year = {2021},
  howpublished = {\url{https://github.com/snakers4/silero-vad}}
}

@inproceedings{gong2021ast,
  title = {{AST: Audio Spectrogram Transformer}},
  author = {Yuan Gong and Yu-An Chung and James Glass},
  booktitle = {Interspeech},
  year = {2021},
  eprint = {2104.01778},
  archivePrefix = {arXiv},
  primaryClass = {cs.SD},
  url = {https://arxiv.org/abs/2104.01778}
}

@inproceedings{wu2023clap,
  title = {{Large-Scale Contrastive Language-Audio Pretraining with Feature Fusion and Keyword-to-Caption Augmentation}},
  author = {Yusong Wu and Ke Chen and Tianyu Zhang and Yuchen Hui and Taylor Berg-Kirkpatrick and Shlomo Dubnov},
  booktitle = {IEEE International Conference on Acoustics, Speech and Signal Processing (ICASSP)},
  year = {2023},
  eprint = {2211.06687},
  archivePrefix = {arXiv},
  primaryClass = {cs.SD},
  url = {https://arxiv.org/abs/2211.06687}
}

\clearpage
\beginappendix
\phantomsection
\addcontentsline{toc}{section}{Appendix}
\suppressfloats[t]
\section{Multimodal Failure Insights and Co-Evolution Case Studies}
\label{app:casestudies}

\begin{figure*}[t]
\centering
\includegraphics[width=\linewidth]{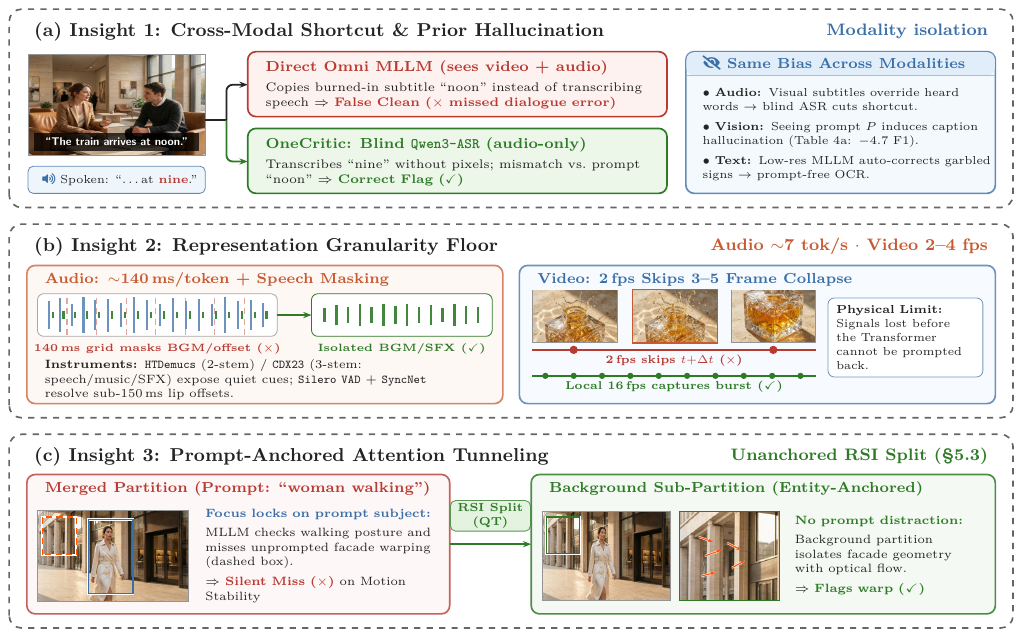}
\caption{\textbf{Multimodal failure gallery across cognitive shortcuts, granularity ceilings, and attention tunneling.} (a)~Burned-in subtitles induce cross-modal copying unless audio is transcribed blindly (\texttt{Qwen3-ASR}). (b)~Coarse audio ($\sim$140\,ms/token) and video (2--4\,fps) representations drop quiet stems, sub-150\,ms lip offsets, and 3--5 frame bursts prior to the Transformer. (c)~Prompt-anchored contexts lock attention onto named subjects and miss unprompted background distortion until RSI Split isolates entity domains.}
\label{fig:app-bottlenecks}
\end{figure*}

\begin{figure*}[t]
\centering
\includegraphics[width=\linewidth]{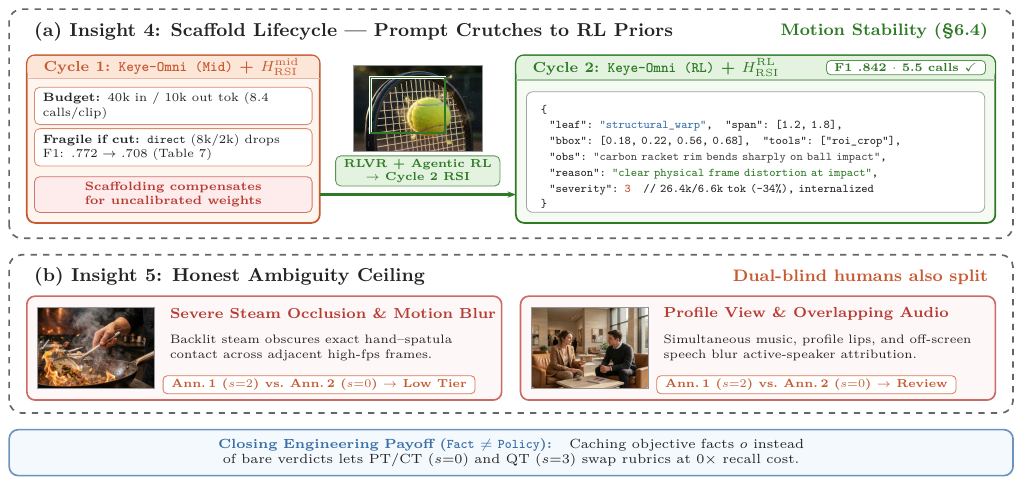}
\caption{\textbf{Co-evolution lifecycle and physical ambiguity boundaries.} (a)~Verifiable RL internalizes decision boundaries so post-RL RSI ($H_{\mathrm{RSI}}^{\mathrm{RL}}$) cuts average token usage by 34\% (40k/10k $\to$ 26.4k/6.6k in/out) while preserving F1 (.842) and emitting identical structured JSON evidence. (b)~Severe steam occlusion and profile multi-speaker overlap remain borderline even for dual-blind human annotators, motivating severity-tiered evidence over brittle binary verdicts. Bottom: caching objective facts $o$ yields $0\times$-recall policy swaps across PT/CT and QT.}
\label{fig:app-lifecycle}
\end{figure*}

Rather than listing isolated qualitative examples, we organize our trajectory findings along five progressive insights into why monolithic MLLMs fail on omni-modal video evaluation and how decoupled harnesses, selective instruments, and verifiable RL address each failure mode (\cref{fig:app-bottlenecks,fig:app-lifecycle}).

\paragraph{Insight 1: Cross-modal shortcuts and prior hallucination.}
Frontier Omni MLLMs routinely substitute easier textual or visual priors for hard perceptual verification (\cref{fig:app-bottlenecks}a). In dialogue clips carrying burned-in subtitles that diverge from the spoken words, an Omni MLLM viewing both modalities copies the clean on-screen text and misses the spoken error; routing isolated speech to blind \texttt{Qwen3-ASR} without visual frames cuts this cross-modal shortcut. The same prior bias recurs on video: exposing the captioner to the generation prompt $P$ induces priming hallucinations ($-4.7$ F1 in \cref{tab:harness-ablation}a), and downsampled signage leads the MLLM to auto-correct warped characters from world knowledge unless prompt-free OCR reads the enlarged RoI crop.

\paragraph{Insight 2: Representation granularity floor ($\sim$7\,tok/s audio and 2--4\,fps video).}
Many apparent reasoning errors are physically caused by input tokenization before the Transformer ever runs (\cref{fig:app-bottlenecks}b). Production Omni audio encoders operate near $\sim$7\,tokens/s ($\approx 140$\,ms per token), while standard video decoding samples at 2--4\,fps (250--500\,ms per frame). Consequently, loud foreground speech masks quiet background music or subtle SFX, 100--150\,ms lip-sync offsets fall inside a single audio token, and 3--5 frame limb collapses vanish between sampled frames. Recovering these signals requires restoring input fidelity (2-stem \texttt{HTDemucs} or 3-stem \texttt{CDX23} separation, frame-accurate \texttt{Silero VAD}/\texttt{SyncNet} alignment, and local 16\,fps resampling) instead of longer prompts.

\paragraph{Insight 3: Prompt-anchored attention tunneling.}
When evaluation criteria share a prompt-conditioned context, MLLM attention locks onto entities explicitly named in $P$ while neglecting unprompted regions (\cref{fig:app-bottlenecks}c). In scenes where the prompt specifies only a walking subject, subtle warping on an unmentioned background building facade passes unflagged inside a merged partition. Under strict Quality-Tuning (QT) budgets, RSI Split decomposes unanchored Motion Stability into entity-specific partitions (living subjects, scene objects, background), allowing the background partition to inspect static geometry with optical-flow readings free from prompt distraction.

\paragraph{Insight 4: Scaffold lifecycle from heavy prompts to RL-internalized priors.}
Complex defensive rubrics and redundant verification steps act as temporary scaffolds for uncalibrated weights (\cref{fig:app-lifecycle}a). Before RL, \texttt{Keye-Omni (Mid)} needs the heavy Cycle~1 harness ($H_{\mathrm{RSI}}^{\mathrm{mid}}$) to separate benign motion blur from structural collapse on Motion Stability; collapsing to \texttt{direct} drops F1 from $.772$ to $.708$ (\cref{tab:simplification}). Once RLVR ($\beta > 1$) internalizes defect geometry, re-running controlled RSI with lean-pipeline prompting ($H_{\mathrm{RSI}}^{\mathrm{RL}}$) cuts token cost by 34\% and prunes calls ($8.4 \to 5.5$) while keeping the full $.842$ F1 intact.

\paragraph{Insight 5: Physical ambiguity ceiling and engineering payoff (\texttt{Fact} $\neq$ \texttt{Policy}).}
Two regimes remain physically ambiguous even after dense resampling and stem separation (\cref{fig:app-lifecycle}b): severe steam or motion-blur occlusion over fine hand--object contact, and overlapping speech/music when speakers turn in profile. Because dual-blind human annotators themselves split on these borderline clips, returning calibrated evidence tiers ($s \in \{0,1,2,3,4\}$) allows production pipelines to escalate low-confidence cases safely. Caching objective observations $o$ instead of final verdicts turns multi-tier filtering into an $O(1)$ rubric projection: the same localized signage or license-plate smear receives $s=3$ under strict QT curation yet $s=0$ (retained) under PT/CT filtering with $0\times$ recall re-run.

\section{MLLM Failure Modes and Three-Principle Instrument Selection}
\label{app:failure-modes}
\label{app:tools}

A common question for tool-augmented MLLM critics is whether stronger foundation models render external instruments obsolete. Our production ablations show that external tools are \textbf{not} uniformly superior to modern Omni MLLMs; instead, we retain an instrument only when it satisfies one of three clear criteria and actively retire legacy classifiers once Omni backbones surpass them:
\begin{enumerate}\setlength{\itemsep}{2pt}
  \item \textbf{Physical and granularity gaps (MLLM structurally weaker):} Audio stem separation (\texttt{HTDemucs} 2-stem vocal/accompaniment for music; \texttt{CDX23} 3-stem speech/music/SFX for general SFX), sub-200\,ms lip-sync and frame-exact speech anchoring (\texttt{Silero VAD}, \texttt{TalkNet-ASD}, \texttt{SyncNet}), metric cross-shot face identity (\texttt{InsightFace}), and prompt-free \texttt{OCR} against prior-driven auto-correction.
  \item \textbf{Compute-efficiency offloading (MLLM capable, but token-prohibitive):} Lightweight 24\,fps shot-boundary pre-detection (\texttt{TransNetV2}, saving $>90\%$ vision tokens compared to native 24\,fps decoding), dense optical flow for cheap quantitative motion/stillness readouts, and RoI crop-and-zoom to reallocate spatial token budget.
  \item \textbf{Modality isolation and active pruning:} Modern Omni MLLMs already transcribe clean speech accurately; blind \texttt{Qwen3-ASR} is retained specifically to cut visual subtitle-copying shortcuts rather than for raw ASR superiority. Conversely, legacy fixed-vocabulary acoustic classifiers (\texttt{AudioSet AST}~\citep{gong2021ast}, \texttt{CLAP}~\citep{wu2023clap}) proved weaker than strong Omni MLLMs on open-vocabulary sound effects (AUC $\approx .55$ in production verification) and were actively pruned from the primary harness.
\end{enumerate}

\Cref{tab:failure-modes} maps recurring MLLM failure modes to their root mechanisms and harness mitigations, while \cref{tab:tools} summarizes the active specialist instruments grouped by the three selection principles above.

\begin{table}[!htb]
\centering\small
\caption{\textbf{Observed MLLM failure modes in omni-modal video evaluation.} Every row reflects verified trajectory failures and mitigations in production logs.}
\label{tab:failure-modes}
\setlength{\tabcolsep}{4.5pt}
\renewcommand{\arraystretch}{1.18}
\begingroup\setbox0=\hbox{%
\begin{tabular}{l >{\raggedright\arraybackslash}p{2.7cm} >{\raggedright\arraybackslash}p{5.1cm} >{\raggedright\arraybackslash}p{6.2cm}}
\toprule
Modality & Failure Mode & Root Mechanism in MLLMs & Mitigation in \critic{} \\
\midrule
\multirow{4}{*}{\textbf{Video}} & Tiny-region & Whole-frame downsampling dilutes $<1\%$ area & Sequential Recall $\to$ RoI crop \& zoom \\
 & Transient / shot-cut & Low uniform fps skips brief breaks \& hard cuts & 24\,fps \texttt{TransNetV2} + local 16\,fps resampling \\
 & Encoder-blindness & Semantic ViTs discard low-level warp \& ID metrics & Optical flow, prompt-free OCR, \texttt{InsightFace} \\
 & Priming / tunneling & Prompt $P$ biases captioning \& locks entity focus & Unprimed captions + RSI Split routing \\
\midrule
\multirow{3}{*}{\textbf{Audio}} & Subtitle-copying & Visually reads burned-in text over spoken audio & Audio-only \texttt{Qwen3-ASR} + \texttt{ForcedAligner} \\
 & Spectral-masking & Loud speech hides quiet BGM/SFX ($\sim$7\,tok/s) & 2-stem \texttt{HTDemucs} / 3-stem \texttt{CDX23} \\
 & Profile-lipsync & Coarse audio tokens \& profile views blur AV offset & \texttt{Silero VAD} + \texttt{TalkNet-ASD} + \texttt{SyncNet} \\
\bottomrule
\end{tabular}%
}
\ifdim\wd0>\linewidth\resizebox{\linewidth}{!}{\usebox0}\else\usebox0\fi\endgroup
\end{table}

\begin{table}[!htb]
\centering\small
\caption{\textbf{Active specialist instruments in \critic{}, grouped by selection principle.} Legacy semantic classifiers (\texttt{AudioSet AST}, \texttt{CLAP}) were retired once surpassed by Omni MLLMs.}
\label{tab:tools}
\setlength{\tabcolsep}{5pt}
\renewcommand{\arraystretch}{1.15}
\begingroup\setbox0=\hbox{%
\begin{tabular}{l l >{\raggedright\arraybackslash}p{5.6cm} >{\raggedright\arraybackslash}p{5.7cm}}
\toprule
Principle & Instrument & Core Measurement & Primary Role \\
\midrule
\multirow{4}{*}{\textbf{Granularity}} & \texttt{HTDemucs} / \texttt{CDX23} & 2-stem (vocal/accomp.) \& 3-stem (speech/music/SFX) & Exposes masked BGM \& SFX stems \\
 & \texttt{Silero VAD} & Frame-accurate speech activity spans & Hard zero-speech skip \& time anchor \\
 & \texttt{TalkNet-ASD} / \texttt{SyncNet} & Active speaker, mouth ratio, sub-200\,ms AV offset & Lip-sync check \& occlusion gating \\
 & \texttt{InsightFace} + OCR & Metric face-ID \& prompt-free OCR & Cross-shot ID \& anti-hallucination check \\
\midrule
\multirow{2}{*}{\textbf{Offloading}} & 24\,fps \texttt{TransNetV2} & Cheap 24\,fps shot-boundary detection & Cuts $>90\%$ vision tokens on multi-shot \\
 & RoI crop + Optical flow & High-res local pixels \& dense motion & Restores tiny regions \& motion cue \\
\midrule
\textbf{Isolation} & \texttt{Qwen3-ASR} + Aligner & Blind audio-only speech transcription & Cuts visual subtitle-copying shortcut \\
\bottomrule
\end{tabular}%
}
\ifdim\wd0>\linewidth\resizebox{\linewidth}{!}{\usebox0}\else\usebox0\fi\endgroup
\end{table}

\section{Relative Criterion Complexity and Distribution-Conditioned Difficulty}
\label{app:complexity}

\begin{figure*}[t!]
\centering
\includegraphics[width=\linewidth]{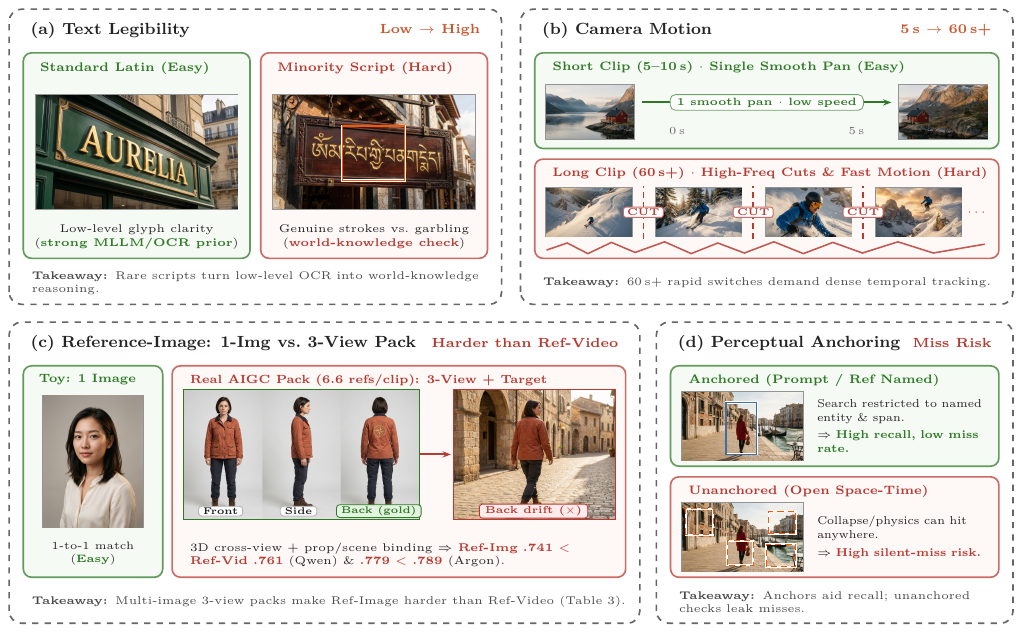}
\caption{\textbf{Distribution-conditioned relative complexity across four evaluation dimensions (\cref{app:complexity}).} (a)~Text Legibility shifts from low-level glyph inspection on high-resource scripts to high world-knowledge verification on minority languages. (b)~Camera-Motion Adherence scales from trivial single moves in short clips to dense, high-speed multi-transition tracking in 60\,s+ videos. (c)~Real AIGC reference packs combine character three-view turnaround sheets (front/side/back), props, and scene plates, making Reference-Image Consistency harder than Reference-Video Consistency on the production distribution (\cref{tab:training-free}). (d)~Explicit prompt/reference anchors narrow inspection to target entities, whereas unanchored criteria suffer elevated silent-miss rates across the full space-time volume.}
\label{fig:app-complexity}
\end{figure*}

All per-criterion metrics reported in this paper should be interpreted as relative values measured on benchmarks drawn from curated evaluation task distributions, not fixed intrinsic difficulty rankings. As generative video workflows evolve, the practical complexity of a criterion depends strongly on input distribution, world-knowledge demand, temporal density, reference composition, and perceptual anchoring (\cref{fig:app-complexity}).

\paragraph{Text Legibility: world-knowledge shift under minority scripts.}
Under standard high-resource scripts (e.g., English or Chinese signage), Text Legibility behaves as a low-complexity visual check that primarily tests spatial resolution and glyph clarity (\cref{fig:app-complexity}a, left). Once generation prompts specify low-resource or minority scripts, however, verifying whether subtle strokes are authentic orthography or generative garbling requires deep language-specific world knowledge (\cref{fig:app-complexity}a, right), sharply elevating the criterion's effective difficulty for both MLLMs and OCR readers.

\paragraph{Camera-Motion Adherence: clip horizon and kinematic density.}
On 5--10\,s clips containing a single smooth pan, tilt, or dolly, camera-motion verification is straightforward (\cref{fig:app-complexity}b, left). In contrast, long-horizon sequences exceeding 60\,s that chain high-frequency shot switches, rapid whip-pans, and large-amplitude compound trajectories demand continuous cross-segment motion integration and precise temporal boundary tracking (\cref{fig:app-complexity}b, right), turning an ostensibly simple criterion into a high-difficulty temporal reasoning problem.

\paragraph{Reference-Image vs.\ Reference-Video Consistency: multi-asset three-view packs.}
Checking identity against a single clean portrait is relatively simple (\cref{fig:app-complexity}c, left). In modern AIGC production, multi-reference generation workflows routinely combine composite static reference packs (averaging 6.6 reference images per clip in our static-reference benchmark) that combine character three-view turnaround sheets (front, side, and back orthographic views), single-character portraits, prop images, and scene plates (\cref{fig:app-complexity}c, right). Verifying a generated video against such packs requires mentally reconstructing 3D appearance across unseen viewpoints, binding multiple entities simultaneously, and catching back-view or accessory drift as subjects rotate. By comparison, Reference-Video Consistency provides continuous motion, lighting, and viewpoint transitions in the reference itself, which explains why Reference-Video Consistency scores higher than Reference-Image Consistency on our evaluation distribution in \cref{tab:training-free} (.761 vs.\ .741 on \texttt{Qwen-3.8-Flash}; .789 vs.\ .779 on \texttt{Gemini-4-Argon}).

\FloatBarrier
\paragraph{Perceptual anchoring: anchored inspection vs.\ unanchored full-volume search.}
Across dimensions, criteria equipped with explicit perceptual anchors (named subjects, prompt checklist items, or reference assets) restrict the critic's search space to bounded entities and moments, yielding higher recall and lower silent-miss rates (\cref{fig:app-complexity}d, left). Conversely, unanchored criteria such as Motion Stability or Physical Plausibility lack a query-specified target: subtle collapse or physics violations can arise anywhere across limbs, handheld props, or background geometry (\cref{fig:app-complexity}d, right), inherently raising miss risk and motivating the entity-anchored RSI Split topology in \cref{sec:rsi:casestudy}.
\FloatBarrier

\end{document}